\documentclass[lettersize,journal]{IEEEtran}
\usepackage{amsmath,amsfonts,amssymb,amsthm}
\usepackage{algorithmic}
\usepackage{algorithm}
\usepackage{booktabs}
\usepackage{multicol}
\usepackage{multirow}
\usepackage{booktabs}
\usepackage{enumerate}
\usepackage{xcolor}
\usepackage{colortbl}
\usepackage{tabularray}
\usepackage{microtype}
\usepackage[utf8]{inputenc}
\usepackage[T1]{fontenc}
\UseTblrLibrary{booktabs}
\usepackage{tabularx}
\usepackage{hhline}
\usepackage{paralist}
\usepackage{array}
\usepackage[caption=false,font=scriptsize,labelfont=sf,textfont=sf]{subfig}
\usepackage{textcomp}
\usepackage{stfloats}
\usepackage{soul}
\usepackage{url}
\usepackage{verbatim}
\usepackage{graphicx}
\usepackage{hhline}
\usepackage{pifont}
\usepackage{bbding}
\usepackage{cite}
\usepackage[colorlinks,
linkcolor=black,
anchorcolor=black,
citecolor=black]{hyperref}
\usepackage{orcidlink}
\newtheoremstyle{nonindentdef}
{5pt}   
{5pt}   
{\normalfont}  
{}      
{\bfseries} 
{.}     
{ }     
{\thmname{#1}\thmnumber{ #2}\thmnote{ (#3)}} 

\theoremstyle{nonindentdef}

\newcommand{\first}[1]{\textcolor{red}{\underline{\textbf{#1}}}}
\newcommand{\second}[1]{\textcolor{blue}{\textbf{#1}}}

\begin{document}

\title{\fontsize{21bp}{24bp}\selectfont Infrared Anti-Submarine Detection for Underwater Vehicles: \\ A Realistic Benchmark and Methodology}

\author{Guoyi~Zhang,~Yanjin~Du,~Zhengyao~Zhao,~Tongsu~Zhang,~Guangsheng~Xu,~Siyang~Chen,\\~Han~Wang,~Xiangpeng~Xu~and~Xiaohu~Zhang
	\thanks{Corresponding authors: \emph{Xiangpeng Xu, Han Wang and Xiaohu Zhang}}
	\thanks{All authors are with the Aircraft Visual Perception (AVP) Lab, School of Aeronautics and Astronautics, Sun Yat-sen University, Shenzhen 518107, Guangdong, China. (email:\href{mailto:zhanggy57@mail2.sysu.edu.cn}{zhanggy57@mail2.sysu.edu.cn})}
}

\markboth{Journal of \LaTeX\ Class Files,~Vol.~14, No.~8, August~2021}%
{Zhang \MakeLowercase{\textit{et al.}}: Infrared Anti-Submarine Detection for Underwater Vehicles: A Realistic Benchmark and Methodology}


\maketitle

\begin{abstract}
Small uncrewed underwater vehicles pose increasing challenges to conventional underwater surveillance owing to their low acoustic and magnetic signatures. Infrared anti-submarine detection exploits thermal-wake imaging as a complementary sensing approach, in which hydrodynamic displacement disturbs the naturally occurring cool-skin layer and generates detectable surface thermal signatures, even without cooling-water discharge. However, progress in this direction is hindered by the lack of pixel-wise annotated real-world datasets and dedicated segmentation methods. The weak thermal responses and spatially discontinuous structures of thermal wakes make local vortex perception difficult, while wind-driven vortices and thermal fronts can exhibit similar local appearances, requiring large-scale contextual reasoning for reliable discrimination. To facilitate research on this task, we establish AVP-IR-Wake-Seg, a large-scale real-world benchmark comprising 59,607 pixel-wise annotated infrared images collected over three years. It covers diverse underwater vehicle types, geographic locations, and environmental conditions, with an environment-aware protocol using calm, windless conditions for training and wind-wave conditions for testing. Furthermore, we propose LRNet, a human-vision-inspired network that progressively integrates fine-grained local vortex perception with global feature-correlation reasoning. Specifically, label-decoupled supervision and detail-body feature fusion facilitate faint vortex localization, while proposed LG-Adapter injects local representations into a pretrained Transformer for global wake recognition and background discrimination. Extensive experiments demonstrate that LRNet outperforms 31 state-of-the-art methods across all 11 evaluation metrics. Experiments on camouflaged object detection and infrared small target detection benchmarks further validate the effectiveness of the proposed semantic interaction mechanism. Upon acceptance, the benchmark will be publicly available at \url{https://github.com/AVP-Group/AVP-IR-Wake-Seg}.
\end{abstract}

\begin{IEEEkeywords}
Uncrewed underwater vehicles, image segmentation, infrared small target, camouflaged object, non-rigid object.
\end{IEEEkeywords}

\section{Introduction}
\begin{figure}[!t]
	\centering
	\includegraphics[width=\linewidth]{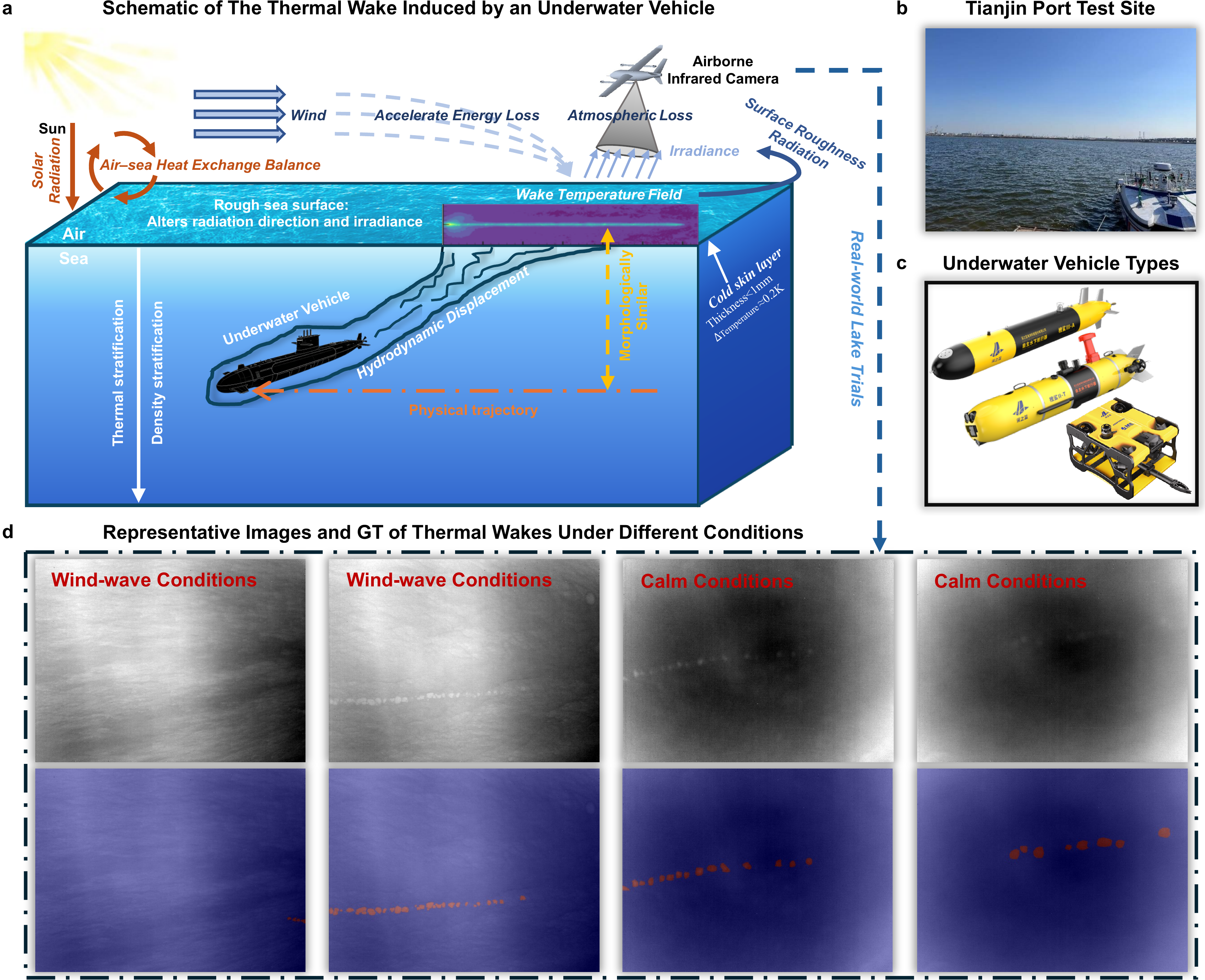}
	\caption{Schematic illustration of thermal wakes generated by underwater vehicles under different environmental conditions. Recent advances in fluid physics \cite{luo2022thermal} have shown that the cool skin layer, a naturally occurring surface layer in lakes and oceans resulting from solar radiation and air–water heat exchange, enables underwater vehicles without cooling-water discharge to generate thermal wakes detectable by high-sensitivity infrared cameras. These wakes can extend over tens of vehicle lengths and persist for several minutes, providing a potential cue for underwater vehicle detection. As illustrated by the comparison between calm and wind-wave conditions, wind-driven surface disturbances introduce complex thermal structures that generate substantial background false alarms, making reliable wake identification considerably more challenging. [For better visual presentation, please zoom in the images.]}
	\label{fig:Compare}   
\end{figure}

\IEEEPARstart{S}{mall} uncrewed underwater vehicles pose increasing challenges to underwater surveillance because of their low acoustic and magnetic signatures. These emerging platforms expose the limitations of conventional detection systems primarily designed for large submarines \cite{zhang2026revealing}. Infrared anti-submarine detection exploits thermal-wake imaging to detect surface thermal disturbances induced by underwater vehicle motion, providing a complementary sensing approach \cite{luo2022thermal}. In particular, as shown in Fig. \ref{fig:Compare}, hydrodynamic displacement can perturb the naturally occurring cool-skin layer \cite{he2024common}, generating detectable thermal wakes even without cooling-water discharge.

However, research on infrared thermal wake segmentation remains hindered by two major challenges. First, large-scale real-world datasets with pixel-wise annotations are lacking. Accurate wake boundaries are essential not only for segmentation but also for characterizing wake morphology, which can provide valuable information about underwater vehicle motion \cite{wang2026surface}. Second, dedicated segmentation methods are still lacking. Individual vortices exhibit extremely weak thermal responses and spatial discontinuities, while wind-driven vortices and thermal fronts may produce similar local appearances. Distinguishing them therefore requires both fine-grained local perception and large-scale contextual reasoning.

To bridge the data gap, we construct AVP-IR-Wake-Seg, a large-scale real-world benchmark comprising 59,607 pixel-wise annotated infrared images collected over three years. It covers diverse underwater vehicle types, geographic locations, and environmental conditions. Guided by fluid physics, we adopt an environment-aware data split, using calm, windless scenes for training and wind-wave scenes for testing. This design evaluates segmentation under complex environmental disturbances that can obscure thermal wakes.

\begin{figure}[!t]
	\centering
	\includegraphics[width=\linewidth]{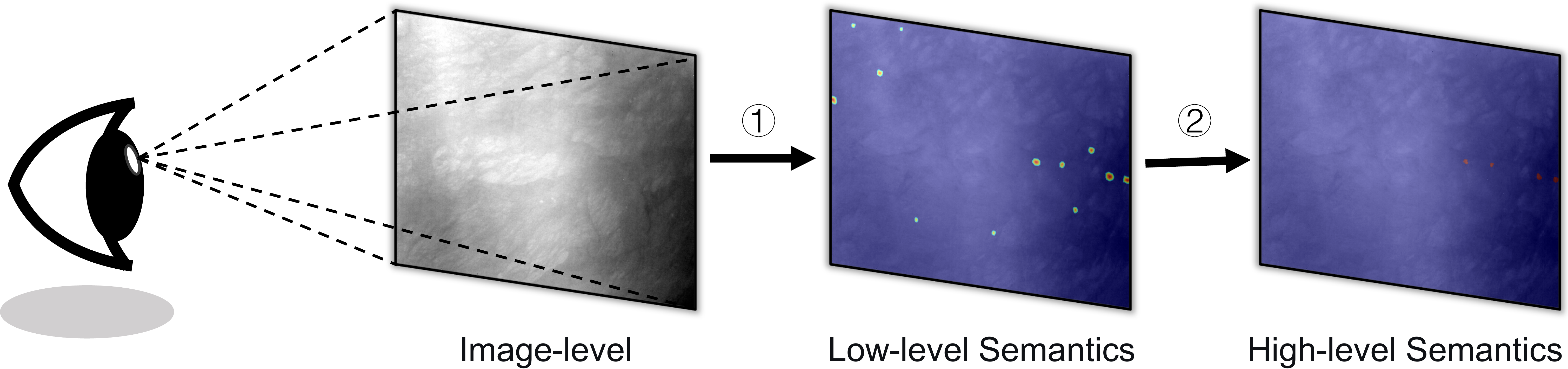}
	\caption{A toy illustration of biological vision, demonstrating how observers detect anti-submarine underwater vehicles. The biological visual process of wake localization primarily consists of two steps: the first step is to localize the low-level semantic cues represented by the vortices, and the second step is to recognize the wake based on the localized vortices by capturing high-level semantic information through global feature-correlation discrimination. [For better visual presentation, please zoom in the images.]}
	\label{fig:MR}   
\end{figure}

Furthermore, we propose LRNet, a dedicated network inspired by hierarchical visual perception, as shown in Fig.\ref{fig:MR}. Its core principle is to first perceive faint local vortices and then recognize the wake through large-scale feature-correlation reasoning. Specifically, a shallow CNN encoder, guided by label-decoupled supervision and detail-body feature fusion, captures subtle vortex structures. These local representations are injected into a pretrained Hiera Transformer \cite{pmlr-v202-ryali23a} through a proposed LG-Adapter, enabling global contextual modeling and discrimination between thermal wakes and background disturbances. Extensive experiments demonstrate that LRNet outperforms 31 state-of-the-art methods across all 11 evaluation metrics. Experiments on three camouflaged object detection benchmarks further validate the effectiveness of the proposed low-to-high-level semantic interaction mechanism.

The contributions of this work are summarized as follows:
\begin{itemize}
	\item We establish AVP-IR-Wake-Seg, a large-scale real-world benchmark with pixel-wise annotations and a challenging cross-condition evaluation protocol for underwater thermal wake segmentation.
	\item We propose LRNet, a human-vision-inspired network that progressively integrates fine-grained vortex perception with large-scale feature-correlation reasoning to distinguish faint thermal wakes from complex background disturbances.
	\item Extensive experiments demonstrate the effectiveness of LRNet and its key components on underwater thermal wake segmentation, with further validation on  camouflaged object detection and infrared small target detection benchmarks.
\end{itemize}
The rest of this paper is organized as follows. Section~\ref{Section:Related_Work} reviews related works; Section~\ref{Section:Problem_Formulation} presents the dataset construction and statistical analysis; Section~\ref{Section:ProposedMethod} introduces LRNet; Section~\ref{Section:Experiment} reports experimental results; and Section~\ref{Section:Conclusion} concludes the paper.

\section{Related Work}\label{Section:Related_Work}
To the best of our knowledge, no pixel-wise detection algorithm has been developed specifically for the thermal signatures of underwater vehicles diving without cooling-water discharge. We therefore review two closely related areas: infrared small target detection and camouflaged object detection.
\subsection{Infrared Small Target Detection}
In conventional infrared small target detection (IRSTD), distant targets typically appear as point-like structures due to limited spatial resolution and the point spread function (PSF) \cite{11174084}. Their intensity profiles are often approximately Gaussian \cite{yang2025pinwheel}, with target information frequently associated with high-frequency components \cite{yuan2026seeing}. Accordingly, extensive research has focused on local contrast enhancement and frequency-domain feature extraction \cite{11537388,11156113,11373245}, while some studies further exploit target morphology at relatively shorter imaging distances \cite{11816765}. However, these assumptions do not adequately characterize underwater vehicle thermal wakes, which exhibit weak thermal signatures, spatially discontinuous vortex structures, and substantial scale variations. Unlike conventional point-like targets, wake information is not necessarily concentrated in high-frequency components, and individual vortices may be indistinguishable from background fluctuations in terms of local contrast \cite{zhang2026revealing}. Consequently, conventional IRSTD methods may struggle to preserve the spatially distributed and morphologically diverse wake structures while suppressing complex environmental interference. These distinct imaging characteristics call for a dedicated framework that integrates local vortex representation with large-scale structural reasoning.
\subsection{Camouflaged Object Detection}
Camouflaged object detection (COD) methods typically exploit texture, color, boundary, and frequency-domain cues to distinguish concealed objects from their surroundings \cite{10568374,10623294,11169412,10844040,11153753,10834569,11207512,11197268,11455601,11515007}. However, these cues are substantially weakened in infrared thermal wake imagery. Infrared images lack color information and exhibit limited texture variations, while the extremely weak thermal signatures of wakes, sometimes involving temperature differences at the millikelvin scale \cite{zhang2026revealing}, result in indistinct boundaries. Furthermore, many COD methods exploit high-frequency details to capture subtle appearance discrepancies, whereas the discriminative thermal information of underwater vehicle wakes is predominantly concentrated in low-frequency components. Consequently, existing COD methods may struggle to represent weak and spatially discontinuous thermal structures, particularly when individual vortices exhibit limited local contrast against environmental fluctuations. These differences call for feature representations that go beyond conventional appearance-driven cues and exploit large-scale spatial relationships to distinguish trajectory-structured wakes from background interference.
\section{The AVP-IR-Wake-Seg Dataset}\label{Section:Problem_Formulation}
\subsection{Dataset Motivation and Design}
\begin{figure}[]
	\centering
	\includegraphics[width=1\linewidth]{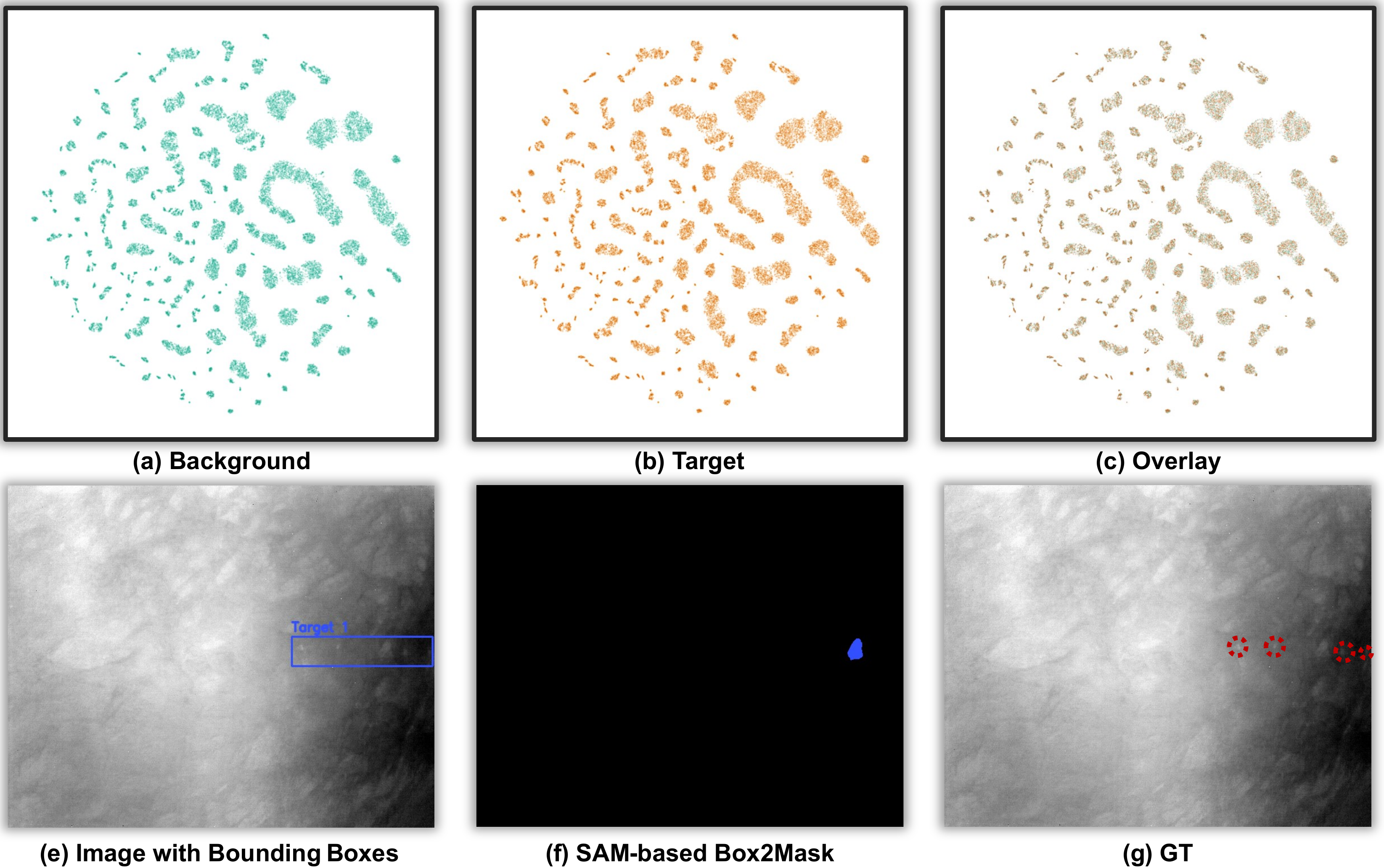}
	\caption{Background dominance within the annotated bounding boxes. (a) t-SNE visualization of the background regions. (b) t-SNE visualization of the regions enclosed by the annotated bounding boxes. (c) Overlay of the two t-SNE embeddings. (d) Illustration of the images with annotated bounding boxes. (e) Conversion of bounding boxes into segmentation masks using SAM \cite{SAM}. (f) Ground-truth (GT). The visualization reveals that background regions dominate the annotated bounding boxes. This is primarily because the wakes manifest as spatially sparse vortex structures, with substantial gaps between adjacent vortices. Given the extremely weak thermal signatures of the wakes, their reliable automatic annotation is challenging. [For better visual presentation, please zoom in the images.]}
	\label{fig:Box2Mask}
\end{figure}
Our preliminary experiments revealed that bounding-box annotations are inadequate for training reliable detectors for underwater vehicle thermal wakes. As illustrated in Fig.~\ref{fig:Box2Mask}, the wakes exhibit spatially sparse and morphologically diverse vortex structures, resulting in substantial background dominance within the annotated boxes. Under strict data partitioning, this weak and spatially imprecise supervision leads to severe overfitting and poor generalization. To address this limitation, we construct AVP-IR-Wake-Seg, a pixel-level annotated dataset derived primarily from AVP-IR-Wake \cite{zhang2026revealing}, with three key improvements: (1) a more challenging cross-condition split, using no-wind scenes for training and predominantly wind-wave scenes for testing, to evaluate generalization under practically relevant environmental conditions; (2) the inclusion of additional field data collected in Shenzhen, Zhuhai, and Tianjin during autumn 2025, thereby enriching data coverage; and (3) more accurate pixel-level annotations obtained through expert manual delineation. Specifically, samples with ambiguous target locations were excluded, as conventional box-to-mask conversion methods, such as SAM~\cite{SAM}, cannot reliably delineate these extremely weak and spatially discontinuous thermal signatures against complex background clutter.
\subsection{Dataset Statistic}
\begin{table*}[t]
	\centering
	\caption{Comparison of AVP-IR-Wake-Seg with representative COD and IRSTD benchmarks.}
	\label{Tab:DatasetComparison}
	\setlength{\tabcolsep}{3pt}
	\begin{tabularx}{\textwidth}{
			@{}
			l
			c
			c
			c
			>{\centering\arraybackslash}X
			>{\centering\arraybackslash}X
			r
			r
			c
			@{}
		}
		\noalign{\hrule height 1pt}
		Benchmark &
		Modality &
		Source &
		Scene Type &
		Background Type &
		Target Characteristics &
		Train &
		Test &
		Annotation \\
		\noalign{\hrule height 1pt}
		COD10K
		& RGB & Real
		& Terrestrial
		& Natural scenes
		& Camouflaged objects
		& 3,040 & 2,026
		& Pixel mask \\
		CAMO
		& RGB & Real
		& Terrestrial
		& Natural scenes
		& Camouflaged objects
		& 1,000
		& 250
		& Pixel mask \\
		IRSTD-1K
		& IR & Real
		& Terrestrial
		& Natural scenes
		& Point / Extended
		& 800 & 201
		& Pixel mask \\
		NUDT-SIRST
		& IR & Synthetic
		& Multiple scenes
		& Simulated backgrounds
		& Extended targets
		& 663 & 664
		& Pixel mask \\
		SIRST-Aug
		& IR & Synthetic
		& Terrestrial
		& Natural scenes
		& Point-like targets
		& 8,525 & 545
		& Pixel mask \\
		\midrule
		\textbf{AVP-IR-Wake-Seg}
		& \textbf{IR}
		& \textbf{Real}
		& \textbf{Aquatic}
		& \textbf{Dynamic water surface}
		& \textbf{Stripes / Vortices / Mixed}
		& \textbf{30,265}
		& \textbf{29,342}
		& \textbf{Pixel mask} \\
		
		\noalign{\hrule height 1pt}
	\end{tabularx}
\end{table*}
\begin{figure}[]
	\centering
	\includegraphics[width=1\linewidth]{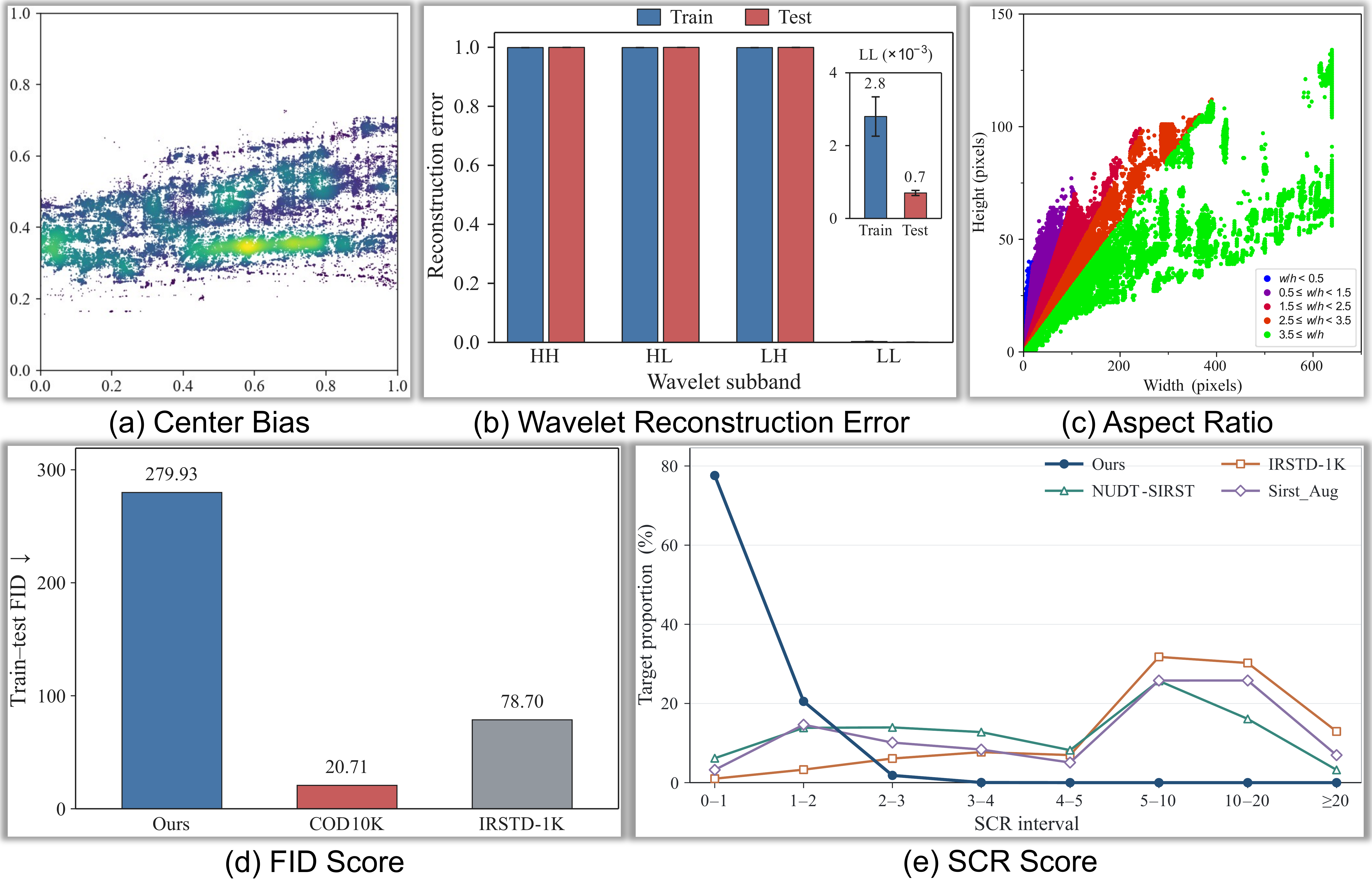}
	\caption{Statistical analysis of the AVP-IR-Wake-Seg dataset. (a) Spatial distribution of target centers. (b) Wavelet reconstruction errors across different frequency subbands. Given the 20 mK sensitivity of the thermal camera, both wake targets and backgrounds predominantly exhibit low-frequency characteristics, while high-frequency components are largely dominated by sensor noise rather than discriminative target information. (c) Distribution of target aspect ratios. (d) FID-based comparison of training and test distributions across existing datasets under a unified evaluation protocol. (e) Distribution of target sizes measured by signal-to-clutter ratio (SCR) \cite{ISNet}. These statistics characterize the spatial, spectral, morphological, and distributional properties of the dataset. [For better visual presentation, please zoom in the images.]}
	\label{fig:Dataset_Statistic}
\end{figure}
\begin{figure}[]
	\centering
	\includegraphics[width=1\linewidth]{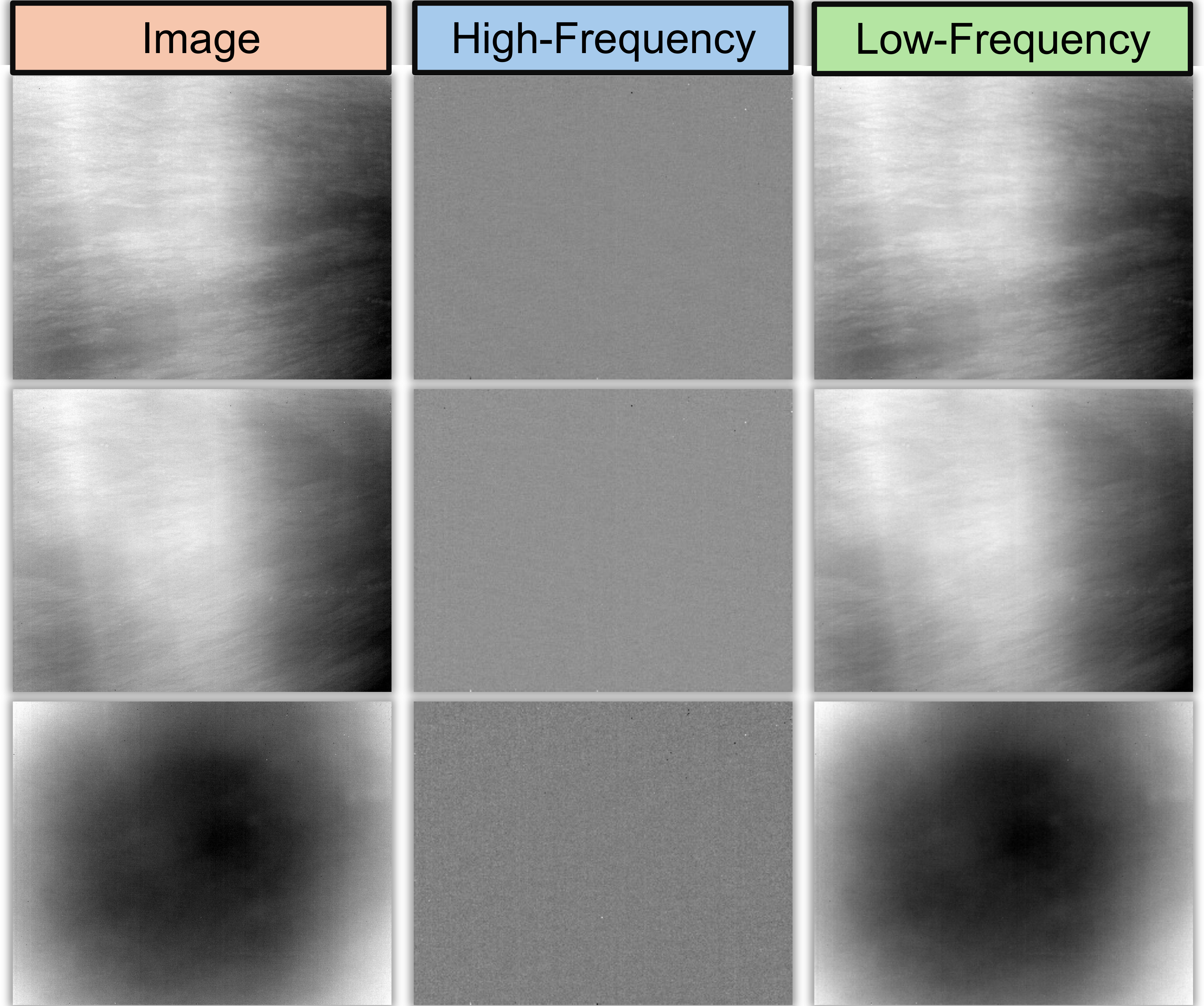}
	\caption{Qualitative wavelet decomposition of thermal images. Target and background information is predominantly concentrated in the low-frequency components, whereas the high-frequency components (computed as in HFP-SAM \cite{11455601}) mainly contain sensor noise. This is because the camera's 20 mK Noise Equivalent Temperature Difference (NETD) significantly exceeds the temperature difference of the wake. [For better visual presentation, please zoom in the images.]}
	\label{fig:Freq}
\end{figure}
To further characterize AVP-IR-Wake-Seg, we analyze its spatial, spectral, morphological, and contrast distributions, as shown in Fig.~\ref{fig:Dataset_Statistic}. Fig.~\ref{fig:Dataset_Statistic}(a) shows that target centers cover a relatively broad image region, while Fig.~\ref{fig:Dataset_Statistic}(c) reveals substantial variations in target aspect ratios, reflecting the diverse morphologies of elongated stripes and spatially discontinuous vortices. Regarding spectral characteristics, Fig.~\ref{fig:Dataset_Statistic}(b) shows that the reconstruction errors of high-frequency subbands (HH, HL, and LH) approach 1, whereas that of the low-frequency subband (LL) remains on the order of $10^{-3}$. As further illustrated in Fig.~\ref{fig:Freq}, effective image structures are predominantly preserved in low-frequency components, while high-frequency components are largely dominated by sensor noise. Furthermore, Fig.~\ref{fig:Dataset_Statistic}(d) reveals a substantial train-test FID of 279.93, considerably higher than those of COD10K and IRSTD-1K, reflecting the distribution gap between the training and test sets under different environmental conditions. Fig.~\ref{fig:Dataset_Statistic}(e) further indicates that approximately 98\% of the targets have SCR values below 2, highlighting their extremely weak target-background contrast. Finally, as summarized in Tab.~\ref{Tab:DatasetComparison}, unlike existing COD and IRSTD benchmarks \cite{ISNet,DNANet,AGPCNet} that predominantly focus on terrestrial scenes and conventional camouflaged or point-like targets, AVP-IR-Wake-Seg provides a large-scale, real-world infrared benchmark featuring dynamic aquatic backgrounds and diverse stripe- and vortex-shaped structures, with 30,265 training and 29,342 test images annotated at the pixel level. Collectively, these characteristics establish AVP-IR-Wake-Seg as a challenging benchmark for infrared segmentation under complex aquatic conditions.

\section{Methodology}\label{Section:ProposedMethod}
\begin{figure*}[!t]
	\centering
	\includegraphics[width=1\linewidth]{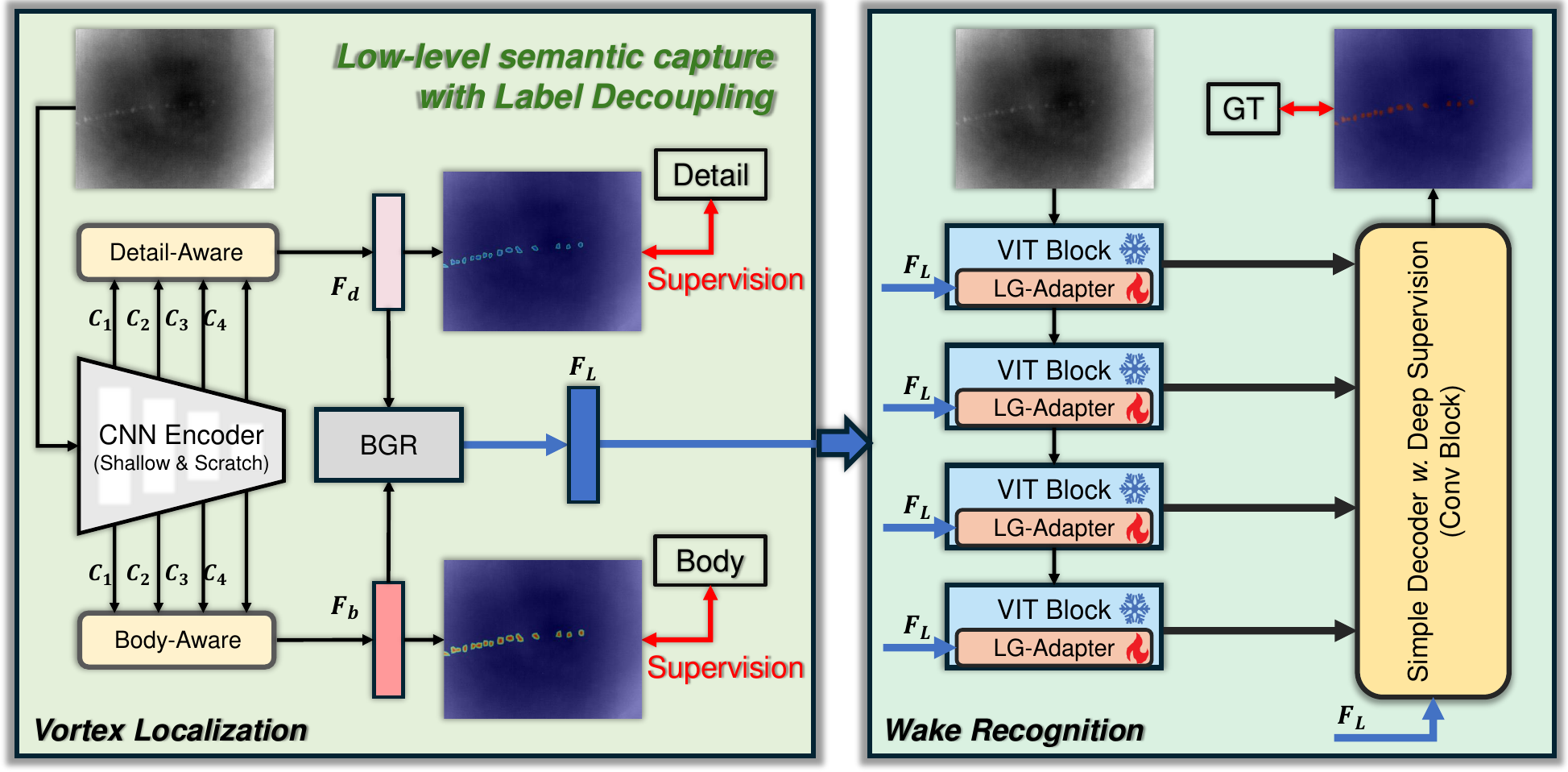}
	\caption{Overview of the proposed LRNet. It consists of vortex localization and wake recognition: a CNN captures low-level vortex semantics with label-decoupling supervision; fused detail/body features are passed to the wake recognition module, where LG-Adapter injects vortex semantics into a Transformer encoder for high-level global modeling and wind-driven false-alarm discrimination; a simple decoder outputs the final mask. [For better visual presentation, please zoom in the images.]}
	\label{fig:OverallofLRNet}
\end{figure*}
\subsection{Overview Architecture}
The wake consists of spatially discrete vortices, potentially separated by large gaps. Individual vortex signatures are extremely faint and therefore require fine-grained local representations, whereas their global spatial arrangement reflects the vehicle trajectory. False alarms primarily arise from wind-driven vortices generated by similar kinetic-to-thermal conversion processes. Although an individual background vortex may be indistinguishable from a wake vortex, background vortices tend to align along thermal fronts and exhibit distinct global spatial patterns \cite{zhang2026revealing}. This suggests that, once local vortices are identified, target–background discrimination can be achieved through large-scale feature-correlation modeling.

Motivated by these characteristics, LRNet comprises two main stages, as illustrated in Fig. \ref{fig:OverallofLRNet}. The vortex localization stage employs a shallow CNN trained from scratch, together with detail-aware and body-aware decoders under label-decoupled supervision to capture complementary vortex details and body structures. Their outputs, $\boldsymbol{F_d}$ and $\boldsymbol{F_b}$, are fused into a low-level vortex representation $\boldsymbol{F_L}$. This representation is then introduced into the wake recognition stage, which adopts a pretrained Hiera encoder. While keeping the encoder frozen, we introduce an LG-Adapter to inject local vortex information into its high-level semantic representations, compensating for the limited local inductive bias of the Transformer \cite{liu2023infrared} and preserving fine-grained vortex cues. The self-attention layers subsequently exploit large-scale feature correlations to distinguish trajectory-structured wakes from background interference. Finally, a lightweight convolutional decoder with deep supervision produces the wake segmentation mask.
\subsection{Vortex Location Stage}
\subsubsection{CNN Encoder} Unlike conventional infrared point targets, underwater thermal wakes exhibit relatively uniform intensity distributions and spatially discontinuous vortex structures. Since discriminative wake information is predominantly preserved in low-frequency components, we avoid high-frequency-dependent priors and adopt a shallow CNN to retain fine-grained vortex representations. 
The CNN encoder consists of four stages composed of residual blocks. For an input feature map \(\mathbf{X} \in\mathbb{R}^{W\times H \times C}\), each residual block computes:
\begin{equation}
	\mathbf{X}^{\prime}=\mathbf{X}+\lambda_1\left(\mathrm{Norm}_1(\mathrm{ReLU}(\mathrm{Conv}_{3\times3}(\mathbf{X})))\right),
\end{equation}
\begin{equation}
	\mathbf{X}^{\prime\prime}=\mathbf{X}^{\prime}+\lambda_2\left(\mathrm{Norm}_2(\mathrm{ReLU}(\mathrm{Conv}_{3\times3}(\mathbf{X}^{\prime})))\right),
\end{equation}
where \(\mathrm{Norm}(\cdot)\) is Group Normalization \cite{wu2018group}, and \(\lambda_1, \lambda_2\) are learnable residual weights in the LayerScale \cite{touvron2021going} mechanism to control the residual flow. Given an input image \(\boldsymbol{I} \in \mathbb{R}^{H \times W}\), the spatial resolution is progressively halved via downsampling operations between stages. Consequently, the spatial dimensions of the four output feature maps \(\{\boldsymbol{C}_i\}_{i=1}^4\) are \([H, W]\), \([H/2, W/2]\), \([H/4, W/4]\), and \([H/8, W/8]\), respectively. In this hierarchical design, the shallow features (\textit{e.g.}, \(\boldsymbol{C}_1, \boldsymbol{C}_2\)) retain rich spatial details crucial for capturing extremely faint vortex signals, while the deeper features (\textit{e.g.}, \(\boldsymbol{C}_3, \boldsymbol{C}_4\)) encode more abstract semantic context. These multi-scale features are then forwarded to the Aware Decoders for dense feature integration.

\subsubsection{Aware Decoder} The Aware Decoders (Detail-Aware and Body-Aware) guide the CNN features toward vortex representation before their injection into the Transformer, preventing randomly initialized features from disrupting pretrained representations. Although driven by different supervision signals, both decoders share the same lightweight U-Net architecture, with residual blocks replacing standard double convolutions. This simple design also facilitates effective gradient propagation to the CNN encoder. Given the four encoder feature maps \(\{\boldsymbol{C}_i\}_{i=1}^4\), the bottom-up decoding process is formulated as:
\begin{equation}
	\boldsymbol{D}_4 = \mathrm{ResBlock}(\boldsymbol{C}_4),
\end{equation}
\begin{equation}
	\boldsymbol{D}_i = \mathrm{ResBlock}\Big(\mathrm{Concat}\big(\uparrow_2(\boldsymbol{D}_{i+1}), \boldsymbol{C}_i\big)\Big), i = 3, 2, 1,
\end{equation}
\begin{equation}
	\boldsymbol{Y} = \mathrm{Conv}_{1\times1}(\boldsymbol{D}_1),
\end{equation}
where \(\uparrow_2(\cdot)\) and \(\mathrm{Concat}(\cdot)\) denote 2\(\times\) upsampling and channel-wise concatenation, respectively. Through this decoding process, the detail-aware decoder and the body-aware decoder yield the final representations \(\boldsymbol{F_d}\) and \(\boldsymbol{F_b}\), as well as the predictions \(\boldsymbol{P}_{\mathrm{Detail}}\) and \(\boldsymbol{P}_{\mathrm{Body}}\) used for supervision.

\subsubsection{BGR Module} The BGR module fuses the detail-aware feature \(\boldsymbol{F}_d\) and the body-aware feature \(\boldsymbol{F}_b\). Since the detail information focuses more on target boundaries, \(\boldsymbol{F}_d\) serves as a spatial attention weight to guide \(\boldsymbol{F}_b\) in localizing the vortex regions. The computation is formulated as:
\begin{equation}
		\mathbf{X}_0 = \mathrm{Conv}_{3\times3}(\boldsymbol{F}_d \odot \boldsymbol{F}_b) + \boldsymbol{F}_b,
\end{equation}
\begin{equation}
	\hat{\mathbf{X}}_1 = \mathrm{Conv}_{3\times1}(\mathrm{Conv}_{1\times3}(\mathbf{X}_0)),
\end{equation}
\begin{equation}
	\hat{\mathbf{X}}_2 = \mathrm{Conv}_{5\times1}(\mathrm{Conv}_{1\times5}(\mathbf{X}_0)),
\end{equation}
\begin{equation}
	\hat{\mathbf{X}}_3 = \mathrm{Conv}_{7\times1}(\mathrm{Conv}_{1\times7}(\mathbf{X}_0)),
\end{equation}
\begin{equation}
	\boldsymbol{F}_L = \mathrm{Conv}_{1\times1}(\mathrm{Concat}(\hat{\mathbf{X}}_1,\hat{\mathbf{X}}_2,\hat{\mathbf{X}}_3)) \odot \mathbf{X}_0 + \mathbf{X}_0,
\end{equation}
Built upon the attention mechanism, applying multi-scale decomposed convolutions reduces training difficulty and captures multi-scale features to accommodate the substantial variations in target size distribution. Furthermore, the Hadamard product is leveraged to enhance the representational capacity.

\subsubsection{Label Decoupling} 
\begin{figure}[]
	\centering
	\includegraphics[width=1\linewidth]{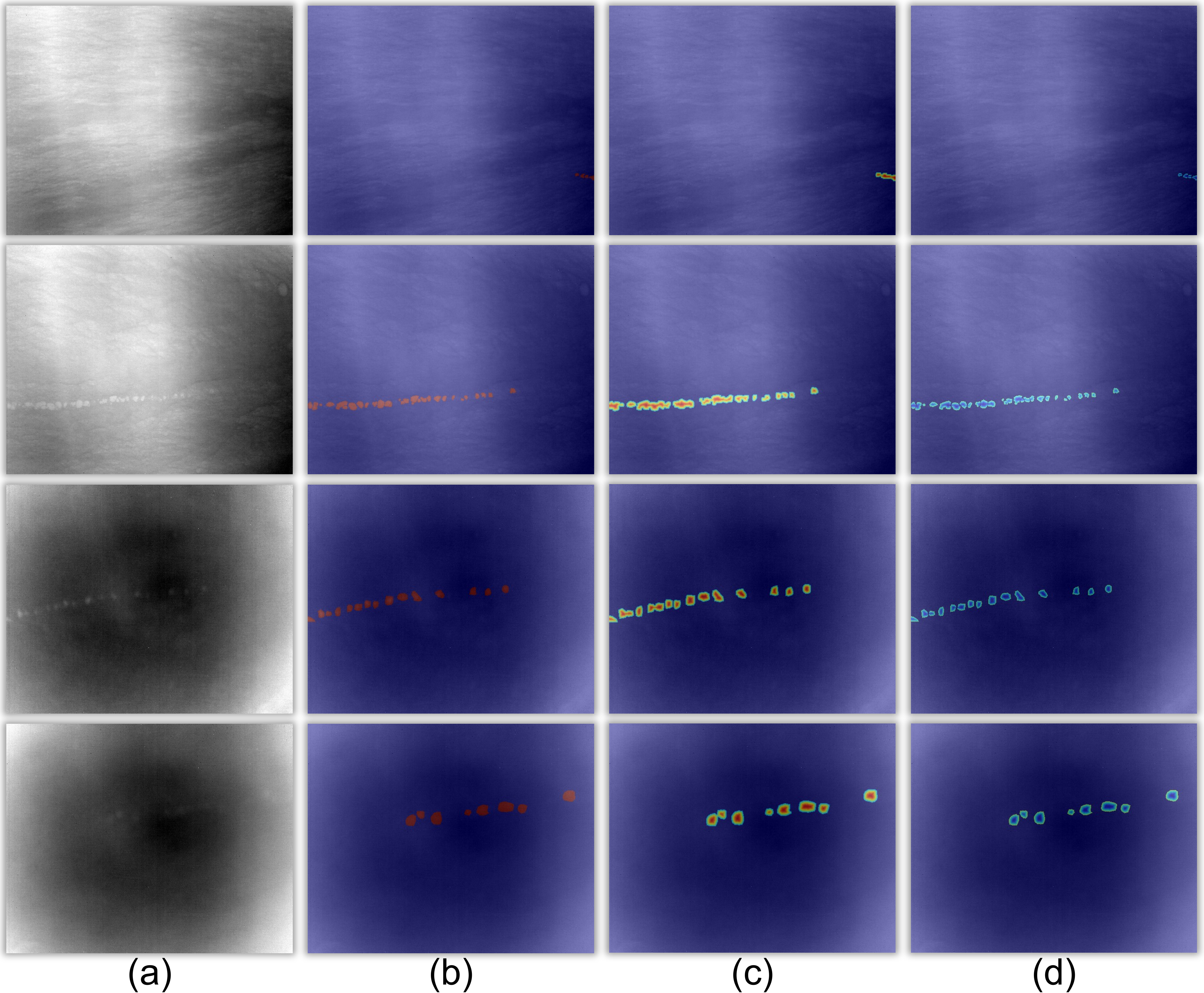}
	\caption{Illustration of the Label Decoupling strategy. (a) Original image. (b) Ground truth (GT). (c) Body label. (d) Detail label. Label decoupling decomposes the mask into body and detail regions with separate supervisions, which breaks the pixel-wise equality of the loss function, thereby guiding the model to explicitly focus on the central body and boundaries. [For better visual presentation, please zoom in the images.]}
	\label{fig:LD}
\end{figure}

The wake is generated by hydrodynamic displacement that modulates the cold skin layer, resulting in indistinct boundaries with the background. While its main body is perceptually salient, its boundaries are difficult to delineate. Conventional GT supervision treats all pixels equally, providing insufficient emphasis on the main body. To address this, we introduce a label decoupling strategy \cite{9158775}, as illustrated in Fig. \ref{fig:LD}, which decomposes the original annotation into body and detail labels. 
Specifically, we apply a distance transformation (DT) to the binary mask \(\mathbf{M}\), computing the distance of each foreground pixel to its nearest background pixel. The resulting distance map is normalized to \([0,1]\), yielding \(\mathbf{M'}\), where larger values indicate pixels closer to the target center. The body and detail labels are then defined as \(\mathbf{BL} = \mathbf{M} \odot \mathbf{M'}\) and \(\mathbf{DL} = \mathbf{M} \odot (\mathbf{1}-\mathbf{M'})\), respectively, emphasizing the main body and boundary details.

\subsection{Wake Recognition Stage}
\subsubsection{Feature Extraction} We employ Hiera \cite{pmlr-v202-ryali23a} as our vision transformer encoder. The encoder transforms the preprocessed image \(\mathbf{I}\) into multi-scale features \(\{\mathbf{X}^s\}_{s=1}^4\). Each stage \(s\) produces \(\mathbf{X}^s \in \mathbb{R}^{H_s \times W_s \times C_s}\) where \([H_s, W_s] = [H/2^{s+1}, W/2^{s+1}]\) and \(C_s \in \{144, 288, 576, 1152\}\). Spatial dimensions halve while channels double at each stage. To preserve the pre-trained visual representation while adapting to the specific vortex semantics, we freeze the Hiera encoder weights and introduce a trainable LG-Adapter. The LG-Adapter takes the extracted multi-scale features \(\{\mathbf{X}^s\}_{s=1}^4\) and the low-level vortex representation \(\boldsymbol{F_L}\) as inputs, performing knowledge adaptation to prevent the ViT from losing vortex information due to its limited local inductive bias.

\subsubsection{LG-Adapter Module} The LG-Adapter is a simple yet effective adapter that simultaneously takes the low-level vortex semantics \(\boldsymbol{F_L}\) and the high-level semantic features \(\mathbf{X}^s\) from the ViT backbone as inputs. The computation is formulated as follows:
\begin{equation}
	\mathbf{X} = \mathbf{X}^s + \mathcal{P}(\mathbf{X}^s),
\end{equation}
\begin{equation}
	\mathbf{U} = \left[ \mathrm{LN}(\mathbf{X}^s) \parallel \mathrm{LN}(\boldsymbol{F}_L) \right],
\end{equation}
\begin{equation}
	\mathbf{R} = \sigma(\mathcal{G}(\mathbf{U})) \odot \mathcal{M}(\mathbf{U}),
\end{equation}
\begin{equation}
	\hat{\mathbf{R}} = \mathbf{X} + \tanh(\alpha) \mathrm{MLP}(\mathbf{R}),
\end{equation}
where \(\mathcal{P}(\cdot)\), \(\mathcal{G}(\cdot)\), and \(\mathcal{M}(\cdot)\) denote the prompt projection, gating, and fusion networks, respectively. The prompt projection and gating networks are implemented using \(1\times1\) convolutions, while the fusion network employs an MLP. The gating mechanism adaptively controls the injection of local vortex features, which may contain background noise, into high-level semantic representations, thereby promoting complementary feature interaction while mitigating potential disruption to the pre-trained ViT representations. \(\mathrm{LN}(\cdot)\) denotes Layer Normalization, \(\parallel\) denotes channel-wise concatenation, \(\sigma(\cdot)\) is the Sigmoid function, and \(\odot\) denotes the Hadamard product. The learnable scaling parameter \(\alpha\) is initialized to zero, allowing the LG-Adapter to begin as an identity mapping and thus preserve the pre-trained ViT representations at the onset of training.

\subsubsection{Simple Decoder with Deep Supervision}
Extensive evidence from binary segmentation suggests that a sufficiently powerful encoder can achieve strong performance with a lightweight decoder. This design is particularly suitable for multi-scale targets, for which progressive feature fusion in a U-shaped architecture facilitates spatial detail recovery \cite{11175541}. Accordingly, we adopt a cascaded decoder composed of simple convolutional blocks. Given an encoder feature map $\mathbf{X}$ and a decoder feature map $\mathbf{Y}$, each decoding stage is formulated as:
\begin{equation}
	\mathbf{O} = \mathrm{ResBlock}(\mathrm{RFB}(\mathbf{X}) + \uparrow_2(\mathbf{Y})), \label{Eq:Decoder}
\end{equation}
where $\mathrm{RFB}(\cdot)$ denotes a receptive field block, which provides multi-scale feature processing and channel dimensionality alignment, as commonly adopted in binary segmentation architectures \cite{xiong2026sam2}. Since accurately segmenting small vortices requires high-resolution spatial details, we additionally inject the $\boldsymbol{F_L}$ features from the vortex localization stage into the decoder and fuse them with the upsampled decoder features following Eq. (\ref{Eq:Decoder}). Finally, deep supervision is applied at multiple decoding stages to facilitate effective optimization.

\subsection{Loss Function}
The total loss function comprises three components: supervision on the body and detail features, and deep supervision on the final mask. The body and detail terms adopt the binary cross-entropy (BCE) loss, while the mask term combines the weighted IoU loss and the BCE loss. The final loss is formulated as:
\begin{equation}
	\mathcal{L}_\mathrm{all} = \mathcal{L}_\mathrm{body} + \mathcal{L}_\mathrm{detail} + \sum_{i=1}^{3} \mathcal{L}_\mathrm{mask}^i,
\end{equation}
where \(\mathcal{L}_\mathrm{mask}^i = \mathcal{L}_\mathrm{IoU}^w(\hat{\mathbf{Y}}_i, \mathbf{Y}) + \mathcal{L}_\mathrm{BCE}^w(\hat{\mathbf{Y}}_i, \mathbf{Y})\). Here, \(\mathbf{Y}\) denotes the ground-truth binary mask, and \(\hat{\mathbf{Y}}_i\) (\(i \in \{1, 2, 3\}\)) represents the predicted mask at the \(i\)-th decoding stage under deep supervision. \(\mathcal{L}_\mathrm{IoU}^w\) and \(\mathcal{L}_\mathrm{BCE}^w\) denote the weighted IoU loss and weighted binary cross-entropy loss, respectively.

\section{Experiment}\label{Section:Experiment}
\subsection{Experimental Setup}
\subsubsection{Evaluation Metrics}
For evaluation, we employ a comprehensive set of binary segmentation metrics \cite{xiong2026sam2}, computed using the standard PySODMetrics library \cite{PySODMetrics}, including $\mathrm{Dice}$, $\mathrm{IoU}$, \(S_{\alpha}\), \(E_{\phi}\), \(F_{\beta}^{w}\), and $\mathrm{MAE}$. Given a prediction map \(P\) and ground truth \(G\), $\mathrm{Dice}$ and $\mathrm{IoU}$ measure pixel-wise overlap, defined as \(\mathrm{Dice}=2TP/(2TP+FP+FN)\) and \(\mathrm{IoU}=TP/(TP+FP+FN)\), respectively. \(S_{\alpha}=\alpha S_o+(1-\alpha)S_r\) evaluates structural similarity by integrating object-aware and region-aware assessments. \(E_{\phi}\) measures enhanced alignment between predictions and ground truth, while its mean, adaptive, and maximum variants (\(E_{\phi}^{\mathrm{mean}}\), \(E_{\phi}^{\mathrm{adp}}\), and \(E_{\phi}^{\mathrm{max}}\)) correspond to averaging, adaptive-threshold evaluation, and maximization over thresholds, respectively. The \(F_{\beta}\)-measure combines precision and recall as \(F_{\beta}=(1+\beta^2)\mathrm{Precision}\cdot\mathrm{Recall}/(\beta^2\mathrm{Precision}+\mathrm{Recall})\), with \(\beta^2=0.3\); its adaptive, mean, and maximum variants follow the same threshold-based evaluation schemes as \(E_{\phi}\). \(F_{\beta}^{w}\) further accounts for spatially weighted prediction errors, while $\mathrm{MAE}$, defined as \(\mathrm{MAE}=N^{-1}\sum_{i=1}^{N}|P_i-G_i|\), quantifies pixel-wise prediction error. Higher values indicate better performance, except for $\mathrm{MAE}$, where lower is better.

\subsubsection{Implementation Details}  Our LRNet is implemented in PyTorch 2.4.1 and trained using the Adam optimizer on an NVIDIA A100 GPU, with an initial learning rate of $1\times10^{-3}$, cosine decay, a batch size of 12, and 20 epochs. All competing methods are retrained using their official implementations and configurations, including the original input resolutions, to ensure a fair comparison.

\subsection{Comparison with State-of-the-Arts}
Given that wake targets encompass highly diverse physical conditions, the thermal characteristics (\textit{e.g.}, intensity) under different conditions exhibit substantial variations. Consequently, the dataset inherently comprises salient, faint, elongated, and point-like targets, as well as their mixtures. Therefore, the selected comparison methods cover Salient Object Detection (SOD), Camouflaged Object Detection (COD), and Infrared Small Target Detection (IRSTD) algorithms.
\begin{table*}[t!]
	\caption{Detection results achieved by different SOTA methods. The best and second results are in \first{red} and \textcolor{blue}{\textbf{blue}}, respectively.}\label{Tab:SOTA}
	\centering
	\setlength{\tabcolsep}{2.0pt}
	\resizebox{\textwidth}{!}{\begin{tabular}{l|c|c|ccccccccccc}
			\noalign{\hrule height 1pt}
			\multicolumn{1}{l|}{\multirow{2}*{Methods}} & \multicolumn{1}{c|}{\multirow{2}*{Venue}} 
			& \multicolumn{1}{c|}{\multirow{2}*{Input Size}}
			& \multicolumn{11}{c}{AVP-IR-Wake-Seg-Test (Number=29342)} \\
			\cline{4-14}
			\multicolumn{1}{l|}{~} &\multicolumn{1}{c|}{~} &\multicolumn{1}{c|}{~} & $\mathrm{Dice}\uparrow$
			&$\mathrm{IoU}\uparrow$
			& $S_{\alpha}\uparrow$
			& $E_{\phi}^{\mathrm{mean}}\uparrow$
			& $F_{\beta}^{w}\uparrow$
			& $\mathrm{MAE}\downarrow$
			& $E_{\phi}^{\mathrm{adp}}\uparrow$
			& $E_{\phi}^{\mathrm{max}}\uparrow$
			& $F_{\beta}^{\mathrm{adp}}\uparrow$
			& $F_{\beta}^{\mathrm{mean}}\uparrow$
			& $F_{\beta}^{\mathrm{max}}\uparrow$\\ \noalign{\hrule height 1pt}
			GateNetV2 \cite{zhao2024towards} & IJCV'24 & 352$\times$352 & .4148 & .3012 & .6525 & .7130 & .3764 & .0151  & .7381 & .7371 & .4293 & .4264 & .4327 \\
			Dual\_SAM \cite{10657195} & CVPR'24 & 512$\times$512 & .6320 & .5052 & .7675 & .8732 & .5904 & .0092  & .8171 & .8944 & .5663 & .6261 & .6641  \\
			MSHNet \cite{MSHNet} & CVPR'24 & 256$\times$256 & .2796 & .1817 & .5497 & .6824 & .2353 & .0277  & .6849 & .6869 & .2817 & .2812 & .2882 \\
			MDSAM \cite{gao2024multi} & MM'24 & 512$\times$512 & .6525 & .5330 & .7748 & .8760 & .6278 & .0094  & .8631 & .8862 & .6297 & .6523 & .6827 \\
			InfMAE \cite{10.1007/978-3-031-72649-1_24} & ECCV'24 & 224$\times$224 & .4393 & .3121 & .6482 & .7384 & .3453 & .0222  & .5920 & .8498 & .3027 & .4055 & .5164 \\
			ZoomNeXt \cite{10568374} & TPAMI'24 & 384$\times$384 & .3439 & .2412 & .6438 & .7087 & .3289 & .0150  & .7659 & .7845 & .3525 & .3929 & .4040 \\
			CamoFormer \cite{10623294} & TPAMI'24 & 384$\times$384 & .6095 & .4838 & .7388  & .8089 & .5442 & .0127 & .7397 & .8922 & .4982 & .5635 & .6511 \\
			Tramba \cite{11226901} & TIP'25 & 352$\times$352 & .6578 & .5373 & .7706 & .8746 & .6215 & .0084 & .8529 & .9067 & .6047 & .6307 & .6840 \\
			FocalTransNet \cite{11146468} & TIP'25 & 352$\times$352 & .4754 & .3411 & .6399 & .7310 & .5137 & .0119 & .7329 & .7329 & .5878 & .5856 & .5878 \\
			HUNTNet \cite{11169412} & TIP'25 & 352$\times$352 & .5970 & .4642 & .7381 & .8702 & .5551 & .0109 & .8193 & .8929 & .5418 & .5828 & .6165 \\
			SENet \cite{10844040} & TIP’25 & 384$\times$384 & .6078 & .4820 & .7390 & .8721 & .5779 & .0112  & .8734 & .8758 & .6071 & .6082 & .6221 \\
			CFRN \cite{11153753}  & TIP’25 & 384$\times$384 & .6701 & .5458 & .7824 & .8940 & .6350 & .0082  & .8257  & .9181  & .5927 & .6519 & .6932  \\
			RADARNet \cite{11267001} & TIP'25 & 704$\times$704 & .4392 & .3127 & .6664 & .7652 & .3718 & .0194  & .6520 & .8231 & .3450 & .4364 & .4871 \\
			SRSNet \cite{11174084} & TIP'25 & 256$\times$256 & .4316 & .3174 & .6517 & .7425 & .4125 & .0155  & .7752 & .7793 & .4554 & .4590 & .4641 \\
			CamoDiffusion \cite{10834569} & TPAMI'25 & 384$\times$384 & .5248 & .4003 & .6999 & .8407 & .4945 & .0125  & .8406 & .8487 & .5151 & .5220 & .5524 \\
			SDNet \cite{11072100} & TPAMI'25 & 384$\times$384 & .4335 & .3020 & .6438 & .7379 & .3290 & .0230  & .5618 & .8425 & .2810 & .4094 & .5133 \\
			LRRNet \cite{11156113}  & TGRS’25 & 256$\times$256 & .5654 & .4451 & .7393 & .8537 & .5336 & .0099  & .8508 & .8607 & .5302 & .5656 & .5930 \\
			RSFUNet \cite{11014512} & TNNLS'25 & 256$\times$256 & .0302 & .0168 & .4353 & .4805 & .0215 & .0958 & .4788 & .4877 & .0261 & .0259 & .0262 \\
			Samba \cite{11093604} & CVPR'25 & 352$\times$352 & \second{.7054} & \second{.5851} & \second{.8046} & \second{.9003} & \second{.6761} & \second{.0078} & \second{.8760} & \second{.9187} & \second{.6518} & \second{.6799} & \second{.7186} \\
			nnWNet \cite{zhou2025nnwnet} & CVPR'25 & 256$\times$256 & .0131 & .0071 & .4661 & .6688 & .0130 & .0367  & .6677 & .6735 & .0167 & .0163 & .0231 \\
			FDConv \cite{chen2025frequency} & CVPR'25 & 256$\times$256 & .0270 & .0153 & .4401 & .5259 & .0204 & .0771 & .5229 & .5355 & .0246 & .0246 & .0247 \\
			PConv \cite{yang2025pinwheel} & AAAI'25 & 256$\times$256 & .0154 & .0080 & .4649 & .6549 & .0131 & .0417 & .6551 & .6583 & .0168 & .0162 & .0231 \\
			CSSAM \cite{11297835} & TPAMI’26 & 384$\times$384 & .3961 & .2780 & .6448 & .7164 & .3978 & .0135  & .7963  & .8050  & .4919 & .4729 & .4934  \\
			CODIB \cite{11207512} & TMM’26 & 384$\times$384 & .6485 & .5220 & .7622 & .8482 & .5972 & .0110  & .7952  & .9115  & .5548 & .6071 & .6920  \\
			DHiF \cite{11373245} & TCSVT'26 & 256$\times$256 & .0192 & .0107 & .4289 & .4834 & .0139 & .0887  & .4806 & .4939 & .0165 & .0164 &  .0231\\
			RPCANet$^{++}$ \cite{11537388} & TPAMI'26 & 256$\times$256 & .3979 & .2766 & .6176 & .6403 & .3036 & .0311  & .5923 & .7704 & .3105 & .3397 & .3831 \\
			EVPv2 \cite{11197268} & TPAMI'26 & 352$\times$352 &\multicolumn{11}{c}{ Fail to converge due to high-frequency components containing only sensor noise }\\
			NS-FPN \cite{yuan2026seeing} & CVPR'26 & 256$\times$256 & .3936 & .2663 & .6065 & .8083 & .3553 & .0177  & .8045 & .8148 & .4003 & .4063 & .4432 \\
			ViT-UWA \cite{11481591} & TIP'26 & 512$\times$512 &\multicolumn{11}{c}{ Fail to converge due to high-frequency components containing only sensor noise }\\
			HFP-SAM \cite{11455601} & TIP'26 & 512$\times$512 &\multicolumn{11}{c}{ Fail to converge due to high-frequency components containing only sensor noise }\\
			GBNet \cite{11515007}  & TIP'26 & 384$\times$384 & .5864 & .4580 & .7209 & .7924 & .5193 & .0128  & .7513  & .8585  & .5063 & .5417 & .6034 \\
			\hline
			LRNet &Ours'26 & 352$\times$352 & \first{.7778} & \first{.6956} & \first{.8599} & \first{.9115} & \first{.7528} & \first{.0064} & \first{.8944} & \first{.9258} & \first{.7388} & \first{.7623} & \first{.7914}\\
			\noalign{\hrule height 1pt}
	\end{tabular}}
\end{table*}
\subsubsection{Quantitative Evaluation}
Tab.~\ref{Tab:SOTA} presents the quantitative comparison with 31 state-of-the-art methods from SOD, COD, and IRSTD. LRNet achieves the best performance across all 11 evaluation metrics. Specifically, it obtains a Dice of 0.7778 and an IoU of 0.6956, surpassing the second-best method by 7.24 and 11.05 percentage points, respectively. It also achieves the highest $S_{\alpha}$ (0.8599), mean $E_{\phi}$ (0.9115), and weighted $F_{\beta}$ (0.7528), together with the lowest MAE (0.0064), a 17.9\% reduction over the previous best result. These improvements reflect its ability to accurately delineate wake regions while preserving their overall structural integrity.
Among the competing methods, SOD and COD approaches provide relatively competitive results but remain limited in handling the weak thermal responses and diverse spatial structures of wake targets. IRSTD methods, in contrast, generally struggle to represent the extended and spatially discontinuous wake patterns. LRNet addresses these challenges through the integration of local vortex representations and global structural reasoning.
\begin{figure*}[!t]
	\centering
	\subfloat[P-R curves.]{
		\includegraphics[width=0.48\textwidth]
		{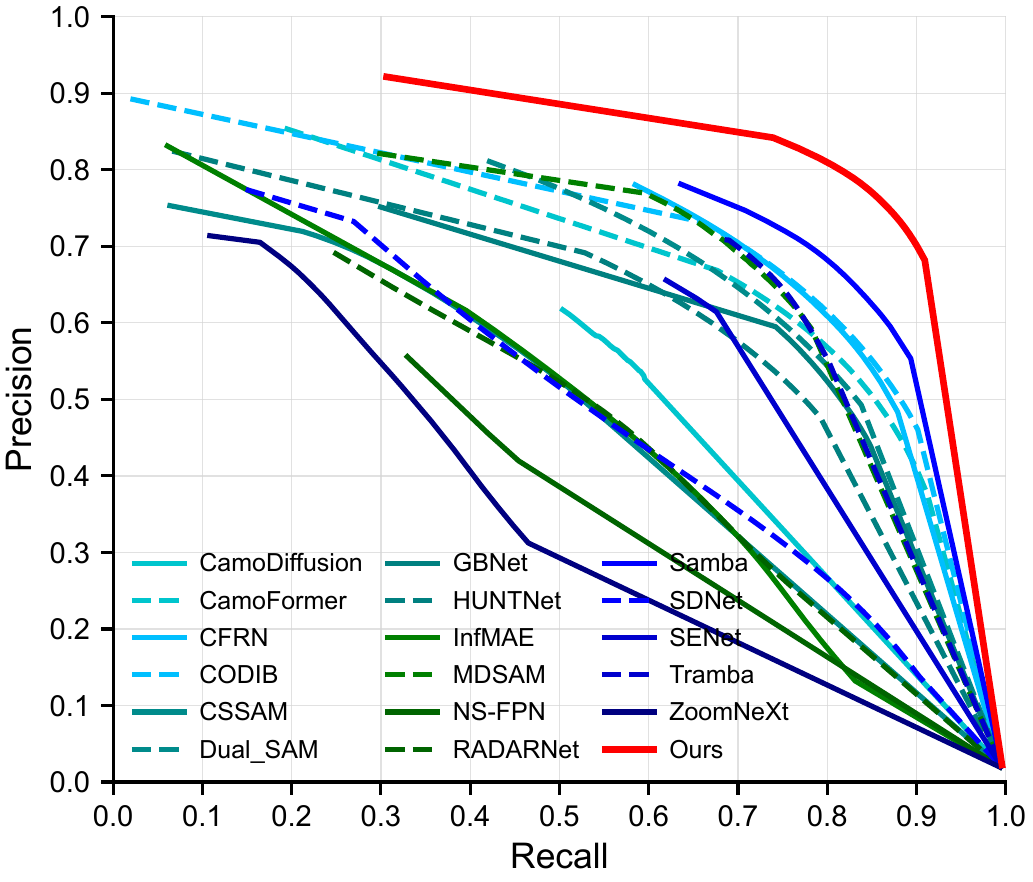}
		\label{fig:pr_curve}
	}
	\hfill
	\subfloat[F-measure curves.]{
		\includegraphics[width=0.48\textwidth]
		{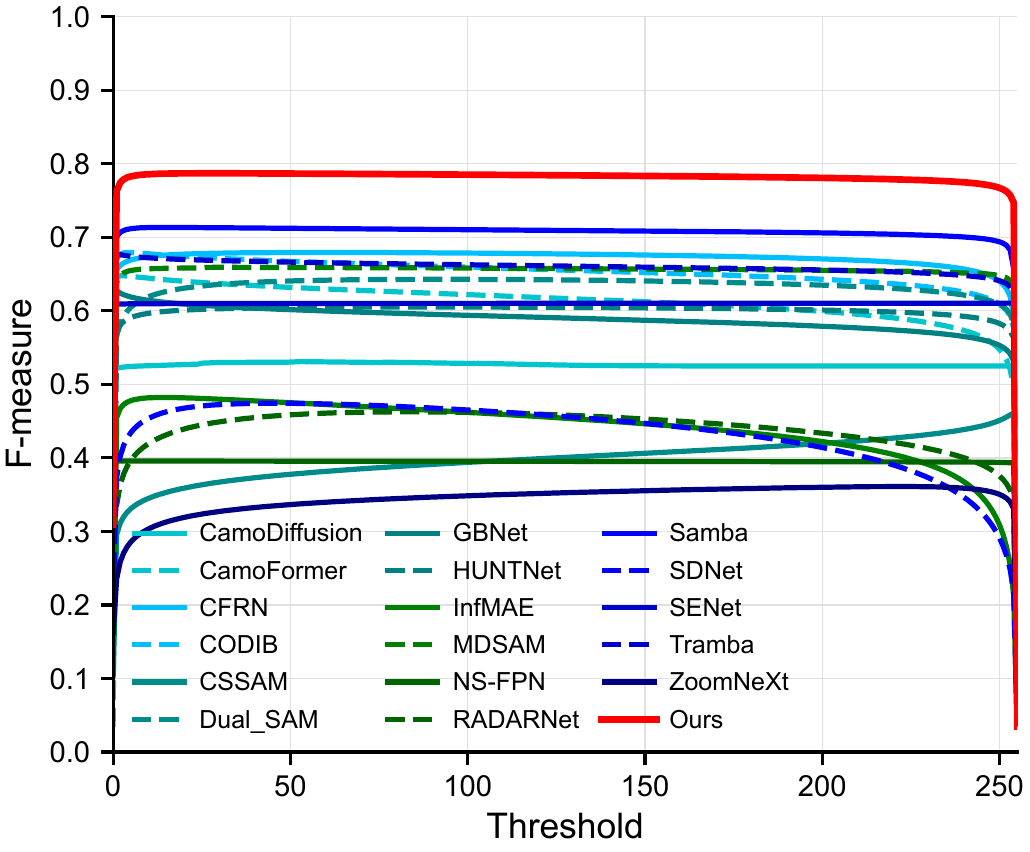}
		\label{fig:fm_curve}
	}
	\caption{Performance comparison of different methods
		on the AVP-IR-Wake-Seg dataset. (a) Precision-recall curves.
		(b) F-measure curves.}
	\label{fig:performance_curves}
\end{figure*}
Furthermore, Fig.~\ref{fig:performance_curves} compares the P-R and F-measure curves of different methods. LRNet achieves a favorable precision–recall trade-off and maintains higher F-measure values across a broad range of thresholds, indicating consistent segmentation performance under different threshold settings.
In addition, LRNet achieves an inference speed of 22.80 FPS. Although this speed is below that of some real-time detection systems, underwater vehicle thermal wakes can persist for several to tens of minutes, making instantaneous detection less critical for wake monitoring. The achieved processing speed is therefore sufficient for analyzing the temporal evolution of such wake signatures.
\subsubsection{Qualitative Evaluation}
\begin{figure*}
	\centering
	\includegraphics[width=\linewidth]{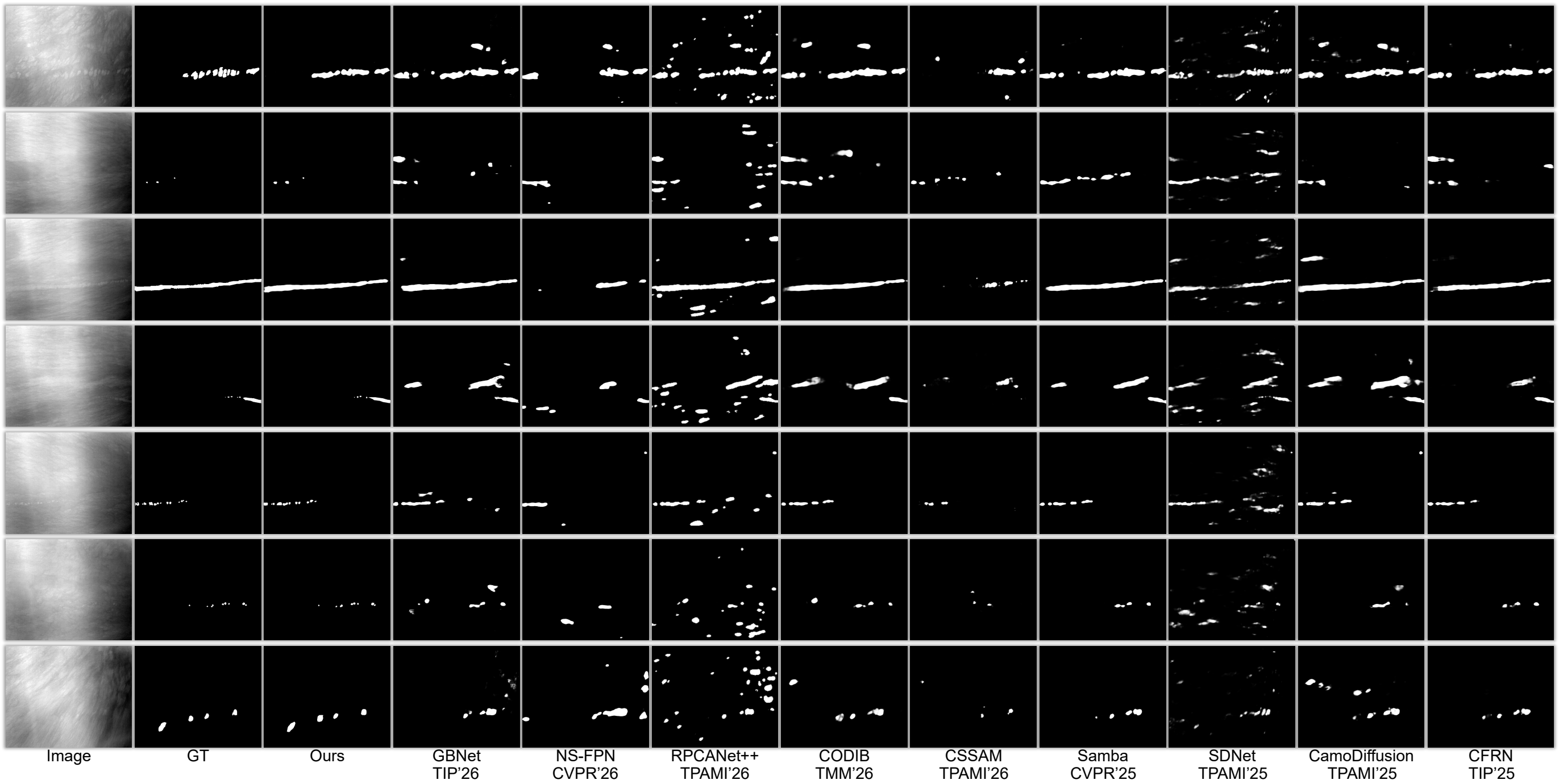}
	\caption{Visual comparison of different models. The proposed method successfully captures low/high-contrast, elongated, and spatially discontinuous target structures, while effectively suppressing complex backgrounds. [For better visual presentation, please zoom in the images.]}
	\label{fig:Visual}   
\end{figure*}
Fig.~\ref{fig:Visual} presents a qualitative comparison of different methods under diverse wake appearances. As shown, underwater vehicle wakes exhibit substantial variations in both morphology and contrast, ranging from elongated continuous stripes to spatially discontinuous vortex clusters and sparse point-like structures. Their thermal responses also vary considerably, resulting in both high- and low-contrast targets against complex backgrounds. Most competing methods struggle to consistently capture these heterogeneous structures, either missing faint targets, producing fragmented predictions, or introducing background interference. In contrast, LRNet accurately preserves the spatial structures of wake targets across different morphological patterns and contrast levels, while effectively suppressing background responses. These visual results further demonstrate its robustness and adaptability to the substantial appearance variations inherent in underwater vehicle wakes.

\subsection{Ablation Study}
\subsubsection{Effectiveness of Individual Components}
\begin{table*}[t!]
	\caption{Ablation Study on the Effectiveness of Individual Components. ViT: Wake Recognition Stage; CNN: Vortex Location Stage; LDS: Label-Decoupling Supervision; LGA: LG-Adapter.  The best and second results are in \first{red} and \textcolor{blue}{\textbf{blue}}, respectively.}\label{Tab:ABS}
	\centering
	\setlength{\tabcolsep}{3.5pt}
	\resizebox{\textwidth}{!}{\begin{tabular}{c|c|c|c|c|ccccccccccc}
			\noalign{\hrule height 1pt}
			\multicolumn{1}{c|}{VIT} & \multicolumn{1}{c|}{CNN}
			& \multicolumn{1}{c|}{LDS}
			& \multicolumn{1}{c|}{BGR}
			& \multicolumn{1}{c|}{LGA}
			& $\mathrm{Dice}\uparrow$
			&$\mathrm{IoU}\uparrow$
			& $S_{\alpha}\uparrow$
			& $E_{\phi}^{\mathrm{mean}}\uparrow$
			& $F_{\beta}^{w}\uparrow$
			& $\mathrm{MAE}\downarrow$
			& $E_{\phi}^{\mathrm{adp}}\uparrow$
			& $E_{\phi}^{\mathrm{max}}\uparrow$
			& $F_{\beta}^{\mathrm{adp}}\uparrow$
			& $F_{\beta}^{\mathrm{mean}}\uparrow$
			& $F_{\beta}^{\mathrm{max}}\uparrow$\\ \noalign{\hrule height 1pt}
			\CheckmarkBold & \XSolidBrush & \XSolidBrush & \XSolidBrush & \XSolidBrush & .5930 & .4707 & .7366 & .8449 & .5540 & .0111  & .8116 & .8577 & .5249 & .5807 & .6241 \\
			\XSolidBrush & \CheckmarkBold & \XSolidBrush & \XSolidBrush & \XSolidBrush & .5703 & .4434 & .7319 & .8287 & .5171 & .0115 & .7962 & .8646 & .5128 & .5509 & .5852\\
			\CheckmarkBold & \CheckmarkBold & \XSolidBrush & \XSolidBrush &  \CheckmarkBold &\multicolumn{11}{c}{ Fails to converge (unconstrained injected low-level semantics) } \\
			\CheckmarkBold & \CheckmarkBold & \CheckmarkBold & \XSolidBrush & \XSolidBrush & \second{.6731} & \second{.5489} & \second{.7908} & \second{.8657} & \second{.6291} & \second{.0091} & \second{.8107} & \second{.9004} & \second{.5884} & \second{.6495} & \second{.7059} \\
			\CheckmarkBold & \CheckmarkBold & \CheckmarkBold & \CheckmarkBold & \CheckmarkBold & \first{.7778} & \first{.6956} & \first{.8599} & \first{.9115} & \first{.7528} & \first{.0064} & \first{.8944} & \first{.9258} & \first{.7388} & \first{.7623} & \first{.7914}\\
			\noalign{\hrule height 1pt}
	\end{tabular}}
\end{table*}
\begin{figure}
	\centering
	\includegraphics[width=\linewidth]{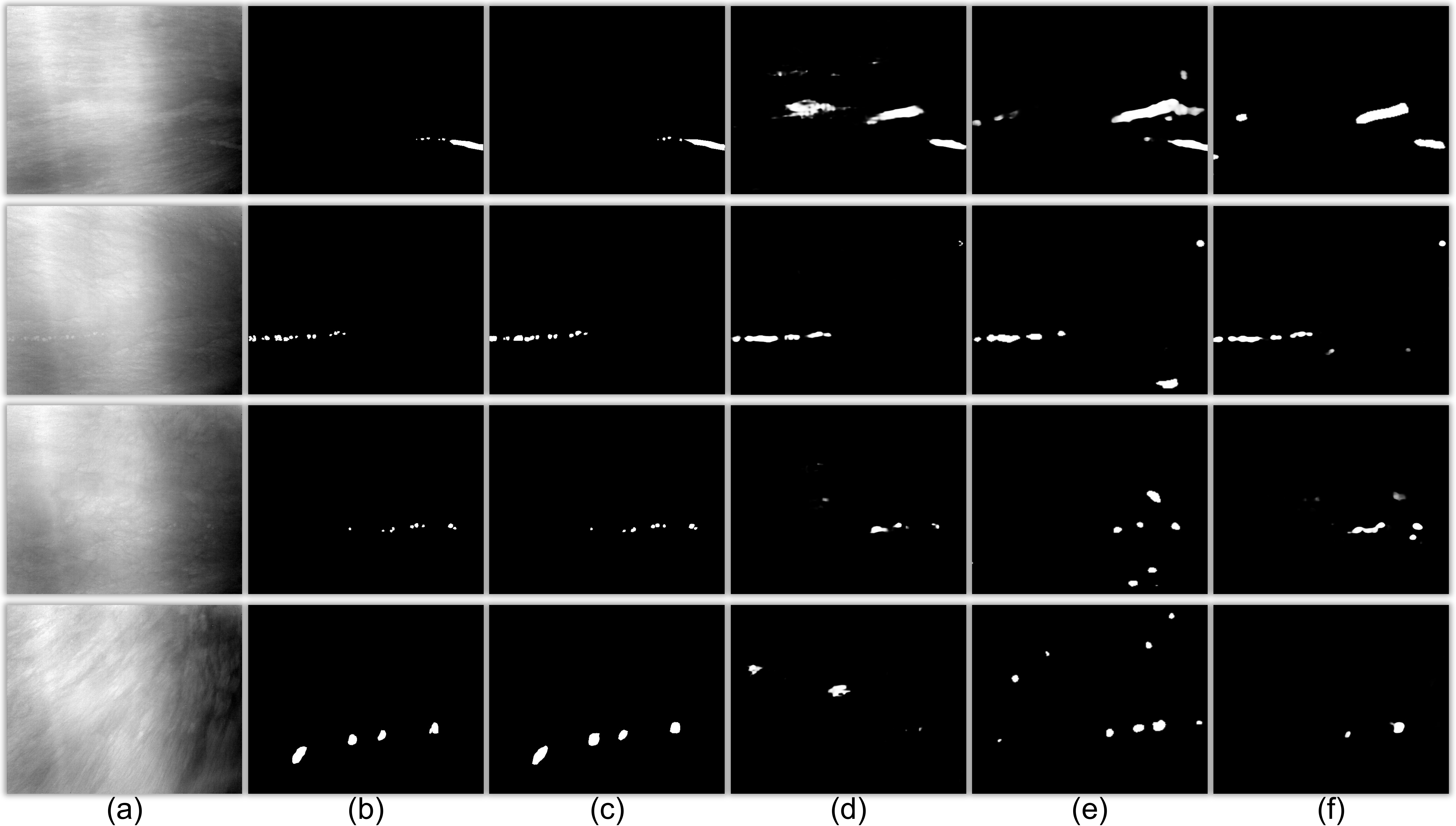}
	\caption{Visual results of the ablation study. (a) Input image. (b) GT. (c) Our LRNet. (d) ViT only. (e) CNN only. (f) With Label Decoupling Supervision (LDS). Our LRNet achieves superior performance on small, faint, and salient targets, particularly in preserving fine structures. In contrast, the ViT-only variant misses faint targets, and the CNN-only variant suffers from numerous false alarms. Although adding LDS improves the performance, it still suffers from severe false alarms and missed detections due to the lack of the LG-Adapter to inject vortex details. [For better visual presentation, please zoom in the images.]}
	\label{fig:ABVisual}   
\end{figure}
To verify the effectiveness of each component, we conduct ablation studies on different component combinations. The quantitative results are presented in Tab. \ref{Tab:ABS}, and the qualitative results are illustrated in Fig. \ref{fig:ABVisual}.
The ViT-only variant struggles to perceive faint vortices, whereas the CNN-only variant suffers from numerous false alarms. Although incorporating Label Decoupling Supervision (LDS) improves performance, the gains are limited due to the absence of the LG-Adapter. In this setup, the fine-grained low-level features captured by the CNN and the high-level semantics extracted by the ViT are merely fused at the final decoder layer. In contrast, introducing the LG-Adapter yields remarkable improvements. By injecting vortex features into the ViT backbone, the model successfully acquires the necessary inductive bias. Furthermore, if LDS is removed, directly injecting CNN features into the ViT leads to convergence failure. This is because the unconstrained features contain substantial noise, which severely misleads the optimization of the ViT.
\subsubsection{Effectiveness of Low- and High-Level Semantic Synergy}
To evaluate the effectiveness of synergizing low- and high-level semantics, we compare the low-high-level semantic synergy with the high-high-level semantic synergy. Specifically, the former constitutes the architecture of our LRNet, while the latter replaces the vortex localization stage with a pre-trained DINOv2 \cite{oquab2023dinov2} backbone for validation.
\begin{table*}[t!]
	\caption{Effectiveness of Low- and High-Level Semantic Synergy. (a) High-high-level semantic synergy (using a pre-trained DINOv2 for vortex localization). (b) Low-high-level semantic synergy (our full LRNet).}\label{Tab:LHS}
	\centering
	\setlength{\tabcolsep}{3.5pt}
	\resizebox{0.8\textwidth}{!}{\begin{tabular}{c|ccccccccccc}
			\noalign{\hrule height 1pt}
			\multicolumn{1}{c|}{Type}
			& $\mathrm{Dice}\uparrow$
			&$\mathrm{IoU}\uparrow$
			& $S_{\alpha}\uparrow$
			& $E_{\phi}^{\mathrm{mean}}\uparrow$
			& $F_{\beta}^{w}\uparrow$
			& $\mathrm{MAE}\downarrow$
			& $E_{\phi}^{\mathrm{adp}}\uparrow$
			& $E_{\phi}^{\mathrm{max}}\uparrow$
			& $F_{\beta}^{\mathrm{adp}}\uparrow$
			& $F_{\beta}^{\mathrm{mean}}\uparrow$
			& $F_{\beta}^{\mathrm{max}}\uparrow$\\ \noalign{\hrule height 1pt}
			(a) & .6244 & .4985 & .7512 & .8810 & .5928 & .0093 & .8675 & .8934 & .5889 & .6071 & .6298\\
			(b) & .7778 & .6956 & .8599 & .9115 & .7528 & .0064 & .8944 & .9258 & .7388 & .7623 & .7914\\
			\noalign{\hrule height 1pt}
	\end{tabular}}
\end{table*}
The results are presented in Tab. \ref{Tab:LHS}. The low-high-level semantic synergy of our method significantly outperforms the high-high-level semantic synergy. This is because the vortices themselves are low-contrast structures that inherently manifest as low-level semantics.
\subsubsection{Effectiveness of Early Fusion of Low-Level and High-Level Semantics}
To validate the effectiveness of the proposed early fusion of low- and high-level semantics, we replace the early fusion (\textit{i.e.}, integrating features within the ViT encoder) with late fusion (\textit{i.e.}, integrating features only at the final decoder) a widely adopted strategy in camouflaged and salient object detection \cite{11207512,11267001}, in our ablation study.
\begin{table*}[t!]
	\caption{Effectiveness of Early Fusion of Low-Level and High-Level Semantics. (a) late fusion (integrating features only at the final decoder). (b) early fusion (integrating features within the ViT encoder, Our LRNet).}\label{Tab:EFS}
	\centering
	\setlength{\tabcolsep}{3.5pt}
	\resizebox{0.8\textwidth}{!}{\begin{tabular}{c|ccccccccccc}
			\noalign{\hrule height 1pt}
			\multicolumn{1}{c|}{Type}
			& $\mathrm{Dice}\uparrow$
			&$\mathrm{IoU}\uparrow$
			& $S_{\alpha}\uparrow$
			& $E_{\phi}^{\mathrm{mean}}\uparrow$
			& $F_{\beta}^{w}\uparrow$
			& $\mathrm{MAE}\downarrow$
			& $E_{\phi}^{\mathrm{adp}}\uparrow$
			& $E_{\phi}^{\mathrm{max}}\uparrow$
			& $F_{\beta}^{\mathrm{adp}}\uparrow$
			& $F_{\beta}^{\mathrm{mean}}\uparrow$
			& $F_{\beta}^{\mathrm{max}}\uparrow$\\ \noalign{\hrule height 1pt}
			(a) & .5855 & .4632 & .7333 & .8049 & .5220 & .0126 & .7302 & .8856 & .4780 & .5448 & .6374\\
			(b) & .7778 & .6956 & .8599 & .9115 & .7528 & .0064 & .8944 & .9258 & .7388 & .7623 & .7914\\
			\noalign{\hrule height 1pt}
	\end{tabular}}
\end{table*}
As reported in Table~\ref{Tab:EFS}, early fusion consistently outperforms late fusion across all 11 evaluation metrics. Specifically, it improves $\mathrm{Dice}$ and $\mathrm{IoU}$ by 19.23 and 23.24 percentage points, respectively, and increases the weighted $F_{\beta}$ by 23.08 percentage points. Meanwhile, $\mathrm{MAE}$ decreases from 0.0126 to 0.0064, representing a 49.2\% reduction. These improvements indicate that integrating low-level details with high-level semantic representations within the ViT encoder enables more effective feature interaction, leading to better localization and structural representation of diverse wake targets.
\subsubsection{Effectiveness of the Proposed LG-Adapter} To evaluate the effectiveness of the proposed LG-Adapter, we compare it with five representative adaptation strategies, including full fine-tuning, LoRA \cite{hu2022lora}, conventional adapter \cite{xiong2026sam2}, side-tuning, and prompt tuning \cite{jia2022vpt}. These comparisons aim to investigate the advantages of LG-Adapter in adapting pretrained representations to the task of underwater vehicle wake segmentation while providing insights into the effectiveness of different adaptation strategies.
\begin{table*}[t!]
	\caption{Effectiveness of the Proposed LG-Adapter. (a) Full fine-tuning. (b) LoRA. (c) Conventional adapter. (d) Side-tuning. (e) Prompt tuning. (f) The proposed LG-Adapter. The best and second results are in \first{red} and \textcolor{blue}{\textbf{blue}}, respectively.}\label{Tab:ELG}
	\centering
	\setlength{\tabcolsep}{3.5pt}
	\resizebox{0.8\textwidth}{!}{\begin{tabular}{c|ccccccccccc}
			\noalign{\hrule height 1pt}
			\multicolumn{1}{c|}{Type}
			& $\mathrm{Dice}\uparrow$
			&$\mathrm{IoU}\uparrow$
			& $S_{\alpha}\uparrow$
			& $E_{\phi}^{\mathrm{mean}}\uparrow$
			& $F_{\beta}^{w}\uparrow$
			& $\mathrm{MAE}\downarrow$
			& $E_{\phi}^{\mathrm{adp}}\uparrow$
			& $E_{\phi}^{\mathrm{max}}\uparrow$
			& $F_{\beta}^{\mathrm{adp}}\uparrow$
			& $F_{\beta}^{\mathrm{mean}}\uparrow$
			& $F_{\beta}^{\mathrm{max}}\uparrow$\\ \noalign{\hrule height 1pt}
			(a) & .5555 & .4308 & .7208 & .8301 & .4986 & .0130 & .7548 & \second{.8804} & .4686 & .5263 & .5966\\
			(b) & .5584 & .4272 & .7202 & \second{.8453} & .5037 & .0122 & .7655 & .8746 & .4813 & .5446 & .5853\\
			(c) & \second{.5930} & \second{.4707} & \second{.7366} & .8449 & \second{.5540} & \second{.0111} & \second{.8116} & .8577 & \second{.5249} & \second{.5807} & \second{.6241}\\
			(d) & .4647 & .3433 & .6562 & .7844 & .3940 & .0188 & .6687 & .8353 & .3349 & .4445 & .5510\\
			(e) & .5345 & .4124 & .6989 & .8282 & .4757 & .0147 & .7542 & .8679 & .4376 & .5112 & .5964 \\\hline
			(f) & \first{.7778} & \first{.6956} & \first{.8599} & \first{.9115} & \first{.7528} & \first{.0064} & \first{.8944} & \first{.9258} & \first{.7388} & \first{.7623} & \first{.7914}\\
			\noalign{\hrule height 1pt}
	\end{tabular}}
\end{table*}
\begin{figure}
	\centering
	\includegraphics[width=\linewidth]{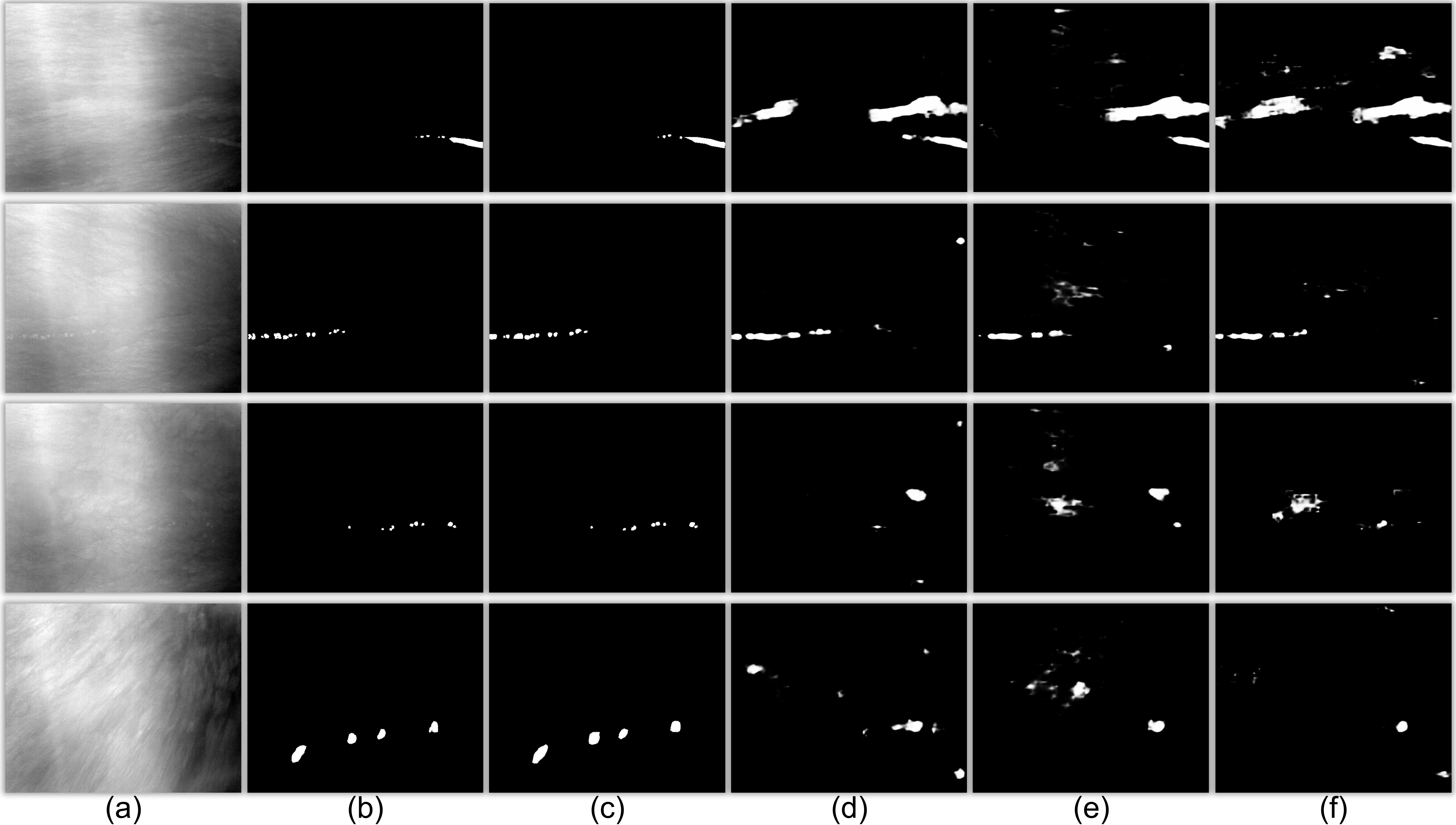}
	\caption{Qualitative comparison of different adaptation strategies. (a) Input image. (b) Ground truth (GT). (c) Ours. (d) Full fine-tuning. (e) Side-tuning. (f) Prompt tuning. The proposed method better captures spatially sparse and discrete vortex structures while effectively suppressing false positives. In contrast, competing methods struggle to detect point-like vortices and produce substantial false positives, owing to insufficient local feature representation and adaptation to weak thermal targets. [For better visual presentation, please zoom in the images.]}
	\label{fig:ABPEFT}   
\end{figure}
As shown in Tab.~\ref{Tab:ELG}, the proposed LG-Adapter achieves the best performance across all 11 evaluation metrics, substantially outperforming the five competing adaptation strategies. Specifically, it improves Dice and IoU by 18.48 and 22.49 percentage points, respectively, over the second-best results, while reducing MAE by 42.3\%. This advantage is further supported by the qualitative comparisons in Fig.~\ref{fig:ABPEFT}, where LG-Adapter better captures spatially sparse and discrete vortex structures, particularly weak point-like targets, while effectively suppressing false positives. These results demonstrate its superior capability to adapt pretrained representations to the distinctive characteristics of underwater vehicle wakes.

\subsubsection{Ablation Study on the Internal Components of the Proposed LG-Adapter}
\begin{table*}[t!]
	\caption{Ablation Study on the Internal Components of the Proposed LG-Adapter. (a) w/o gated feature fusion. (b) w/o low-level–high-level semantic interaction. (c) Full LG-Adapter. The best and second results are in \first{red} and \textcolor{blue}{\textbf{blue}}, respectively.}\label{Tab:EILG}
	\centering
	\setlength{\tabcolsep}{3.5pt}
	\resizebox{0.8\textwidth}{!}{\begin{tabular}{c|ccccccccccc}
			\noalign{\hrule height 1pt}
			\multicolumn{1}{c|}{Type}
			& $\mathrm{Dice}\uparrow$
			&$\mathrm{IoU}\uparrow$
			& $S_{\alpha}\uparrow$
			& $E_{\phi}^{\mathrm{mean}}\uparrow$
			& $F_{\beta}^{w}\uparrow$
			& $\mathrm{MAE}\downarrow$
			& $E_{\phi}^{\mathrm{adp}}\uparrow$
			& $E_{\phi}^{\mathrm{max}}\uparrow$
			& $F_{\beta}^{\mathrm{adp}}\uparrow$
			& $F_{\beta}^{\mathrm{mean}}\uparrow$
			& $F_{\beta}^{\mathrm{max}}\uparrow$\\ \noalign{\hrule height 1pt}
			(a) & \second{.6384} & \second{.5787} & \second{.7790} & \second{.8485} & \second{.6157} & .0245 & \second{.8294} & \second{.8685} & \second{.6041} & \second{.6202} & \second{.6458}\\
			(b) & .5930 & .4707 & .7366 & .8449 & .5540 & \second{.0111} & .8116 & .8577 & .5249 & .5807 & .6241\\
			(c) & \first{.7778} & \first{.6956} & \first{.8599} & \first{.9115} & \first{.7528} & \first{.0064} & \first{.8944} & \first{.9258} & \first{.7388} & \first{.7623} & \first{.7914}\\
			\noalign{\hrule height 1pt}
	\end{tabular}}
\end{table*}
As shown in Tab. \ref{Tab:EILG}, removing gated fusion reduces $\mathrm{Dice}$/$\mathrm{IoU}$ to 0.6384/0.5787, while removing semantic interaction further reduces them to 0.5930/0.4707, effectively reducing the LG-Adapter to a conventional adapter. Both components are therefore essential to its performance.
\subsubsection{Effectiveness of Low-Level Semantic Injection Positions} To verify the effectiveness of low-level semantic injection, we conduct ablation experiments under four configurations: Shallow-stage Injection, Deep-stage Injection, Decoder-only Fusion, and All-stage Injection.
\begin{table*}[t!]
	\caption{Effectiveness of Low-Level Semantic Injection Positions. (a) Shallow-stage Injection. (b) Deep-stage Injection (c) Decoder-only Fusion (d) All-stage Injection. The best and second results are in \first{red} and \textcolor{blue}{\textbf{blue}}, respectively.}\label{Tab:LSI}
	\centering
	\setlength{\tabcolsep}{3.5pt}
	\resizebox{0.8\textwidth}{!}{\begin{tabular}{c|ccccccccccc}
			\noalign{\hrule height 1pt}
			\multicolumn{1}{c|}{Type}
			& $\mathrm{Dice}\uparrow$
			&$\mathrm{IoU}\uparrow$
			& $S_{\alpha}\uparrow$
			& $E_{\phi}^{\mathrm{mean}}\uparrow$
			& $F_{\beta}^{w}\uparrow$
			& $\mathrm{MAE}\downarrow$
			& $E_{\phi}^{\mathrm{adp}}\uparrow$
			& $E_{\phi}^{\mathrm{max}}\uparrow$
			& $F_{\beta}^{\mathrm{adp}}\uparrow$
			& $F_{\beta}^{\mathrm{mean}}\uparrow$
			& $F_{\beta}^{\mathrm{max}}\uparrow$\\ \noalign{\hrule height 1pt}
			(a) & \second{.7443} & \second{.6850} & \second{.8415} & \second{.8952} & \second{.7222} & \second{.0141} & \second{.8767} & \second{.9144} & \second{.7104} & \second{.7262} & \second{.7523}\\
			(b) & .6522 & .5926 & .7871 & .8550 & .6296 & .0232 & .8360 & .8749 & .6179 & .6340 & .6597\\
			(c) & .5855 & .4632 & .7333 & .8049 & .5220 & .0126 & .7302 & .8856 & .4780 & .5448 & .6374\\
			(d) & \first{.7778} & \first{.6956} & \first{.8599} & \first{.9115} & \first{.7528} & \first{.0064} & \first{.8944} & \first{.9258} & \first{.7388} & \first{.7623} & \first{.7914}\\
			\noalign{\hrule height 1pt}
	\end{tabular}}
\end{table*}
As shown in Tab. \ref{Tab:LSI}, shallow-stage injection outperforms deep-stage and decoder-only fusion, highlighting the importance of introducing local features during early encoding. All-stage injection achieves the best results, supporting progressive low-level semantic integration throughout the network.

\subsubsection{Effectiveness of the Proposed BGR}
\begin{table*}[t!]
	\caption{Effectiveness of the Proposed BGR. (a) w/o Gate. (b) w/o Multiscale Convolution (c) Full BGR. The best and second results are in \first{red} and \textcolor{blue}{\textbf{blue}}, respectively.}\label{Tab:BGR}
	\centering
	\setlength{\tabcolsep}{3.5pt}
	\resizebox{0.8\textwidth}{!}{\begin{tabular}{c|ccccccccccc}
			\noalign{\hrule height 1pt}
			\multicolumn{1}{c|}{Type}
			& $\mathrm{Dice}\uparrow$
			&$\mathrm{IoU}\uparrow$
			& $S_{\alpha}\uparrow$
			& $E_{\phi}^{\mathrm{mean}}\uparrow$
			& $F_{\beta}^{w}\uparrow$
			& $\mathrm{MAE}\downarrow$
			& $E_{\phi}^{\mathrm{adp}}\uparrow$
			& $E_{\phi}^{\mathrm{max}}\uparrow$
			& $F_{\beta}^{\mathrm{adp}}\uparrow$
			& $F_{\beta}^{\mathrm{mean}}\uparrow$
			& $F_{\beta}^{\mathrm{max}}\uparrow$\\ \noalign{\hrule height 1pt}
			(a) & .7440 & .6737 & .8391 & .8921 & .7187 & .0126 & .8781 & .9076 & .7080 & .7264 & .7528\\
			(b) & \second{.7510} & \second{.6828} & \second{.8448} & \second{.8968} & \second{.7260} & \second{.0125} & \second{.8787} & \second{.9134} & \second{.7149} & \second{.7326} & \second{.7596}\\
			(c) & \first{.7778} & \first{.6956} & \first{.8599} & \first{.9115} & \first{.7528} & \first{.0064} & \first{.8944} & \first{.9258} & \first{.7388} & \first{.7623} & \first{.7914}\\
			\noalign{\hrule height 1pt}
	\end{tabular}}
\end{table*}
As shown in Tab.~\ref{Tab:BGR}, removing either the gating mechanism or multiscale convolution leads to consistent performance degradation across all evaluation metrics. Specifically, removing the gate and multiscale convolution reduces $\mathrm{Dice}$ from 0.7778 to 0.7440 and 0.7510, respectively. The full BGR achieves the best performance, confirming the complementary roles of adaptive feature selection and multiscale feature extraction.

\subsubsection{Effectiveness of the Label Decoupling Strategy}
\begin{table*}[t!]
	\caption{Effectiveness of the Label Decoupling Strategy. (a) MASK. (b) Only Body (c) Only Detail (d) Label Decoupling. The best and second results are in \first{red} and \textcolor{blue}{\textbf{blue}}, respectively.}\label{Tab:LDS}
	\centering
	\setlength{\tabcolsep}{3.5pt}
	\resizebox{0.8\textwidth}{!}{\begin{tabular}{c|ccccccccccc}
			\noalign{\hrule height 1pt}
			\multicolumn{1}{c|}{Type}
			& $\mathrm{Dice}\uparrow$
			&$\mathrm{IoU}\uparrow$
			& $S_{\alpha}\uparrow$
			& $E_{\phi}^{\mathrm{mean}}\uparrow$
			& $F_{\beta}^{w}\uparrow$
			& $\mathrm{MAE}\downarrow$
			& $E_{\phi}^{\mathrm{adp}}\uparrow$
			& $E_{\phi}^{\mathrm{max}}\uparrow$
			& $F_{\beta}^{\mathrm{adp}}\uparrow$
			& $F_{\beta}^{\mathrm{mean}}\uparrow$
			& $F_{\beta}^{\mathrm{max}}\uparrow$\\ \noalign{\hrule height 1pt}
			(a) & .7506 & .6723 & .8442 & .8949 & .7274 & .0104 & .8776 & .9085 & .7144 & .7366 & .7633\\
			(b) & \second{.7680} & \second{.6855} & \second{.8533} & \second{.9052} & \second{.7421} & \second{.0070} & \second{.8871} & \second{.9196} & \second{.7282} & \second{.7532} & \second{.7827}\\
			(c) & .7010 & .6297 & .8140 & .8681 & .6754 & .0163 & .8538 & .8837 & .6645 & .6833 & .7097\\
			(d) & \first{.7778} & \first{.6956} & \first{.8599} & \first{.9115} & \first{.7528} & \first{.0064} & \first{.8944} & \first{.9258} & \first{.7388} & \first{.7623} & \first{.7914}\\
			\noalign{\hrule height 1pt}
	\end{tabular}}
\end{table*}
To validate the label decoupling strategy, we compare it with holistic mask, body-only, and detail-only supervision. As shown in Tab.~\ref{Tab:LDS}, label decoupling achieves the best results across all 11 metrics, followed by body-only supervision. This indicates that body regions provide more salient and readily identifiable cues, whereas boundaries and fine details are harder to capture. By explicitly decoupling these complementary cues, the label decoupling strategy facilitates more effective wake representation and segmentation.
\subsection{Transfer to Camouflaged Object Detection}
\begin{table}[t]
	\centering
	\caption{Quantitative comparison of our LRNet with SOTA COD methods on three benchmark datasets. The best and second results are in \first{red} and \textcolor{blue}{\textbf{blue}}, respectively.}
	\footnotesize
	\renewcommand{\arraystretch}{1.0}
	\renewcommand{\tabcolsep}{0.7mm}
	\resizebox{\linewidth}{!}{
		\begin{tabular}{l|c|ccc|ccc|ccc}
			\noalign{\hrule height 1pt}
			\multicolumn{1}{c|}{\multirow{2}{*}{Methods}} & \multicolumn{1}{c|}{\multirow{2}*{Venue}} &  \multicolumn{3}{c|}{COD10K\cite{fan2020camouflaged}} & \multicolumn{3}{c|}{NC4K\cite{lv2021simultaneously}} & \multicolumn{3}{c}{CAMO\cite{le2019anabranch}}\\ \cline{3-11}
			{} & {}
			& $S_{\alpha}$ & $F_{\beta}$ & $E_{\phi}$ & $S_{\alpha}$ & $F_{\beta}$ & $E_{\phi}$ & $S_{\alpha}$ & $F_{\beta}$ & $E_{\phi}$\\\noalign{\hrule height 1pt}
			ZoomNeXt \cite{10568374} & TPAMI'24 & .869 & .790 & .921  & .868 &.831 &.925  &.863 &.822 &.911 \\
			VSCode \cite{10656297} & CVPR'24 & .847 & .795 & .925  & .874 &.853 &.930  &.838 &.821 &.909 \\
			CamoDiffusion \cite{10834569} & TPAMI'25 & .881 & .814 & \second{.944}  & .893 &.859 &.942  &.878 &.853 &\first{.940} \\
			BTDGNet \cite{11175548} & TMM'25 & \second{.887} & \second{.818} & .943  & .894 &.851 &.936  &.882 &.845 &.932 \\
			HUNTNet \cite{11169412} & TIP'25 & .878 & .795 & .932  & \second{.895} &.854 &\first{.945}  &.883 &.836 &\second{.938} \\
			SENet \cite{10844040} & TIP'25 & .865 & .780 & .925  & .889 &.843 &.933  &\second{.888} &.847 &.932 \\
			RUN \cite{he2025run} & ICML'25 & .878 &.810 &.941 & .892 &\second{.868} &.940 & .877 & \second{.861} &.934\\
			GBNet \cite{11515007} & TIP'26 & .874 & .781 & .927  & .885 &.837 &.934  &.875 &.836 &.929 \\
			CODIB \cite{11207512} & TMM'26 & .870 & .787 & .931  & .890 &.845 &.936  &.875 &.831 &.927 \\
			\hline
			LRNet & Ours'26 &\first{.903} &\first{.845} &\first{.948} &\first{.908} &\first{.873} &\second{.943} &\first{.892} &\first{.864} &.932\\
			\noalign{\hrule height 1pt}
	\end{tabular}}
	\label{CODRGB_SOTA}
\end{table}
LRNet is inspired by the hierarchical mechanism of human visual perception, in which low-level visual cues progressively guide high-level semantic recognition. A similar process underlies camouflaged object detection (COD), where subtle local discrepancies, such as boundary discontinuities and texture variations, are integrated over broader spatial contexts to identify concealed objects \cite{julesz1981textons}. This perceptual correspondence motivates us to evaluate LRNet on COD, examining whether its low-to-high-level semantic interaction mechanism generalizes beyond underwater thermal wake segmentation. We conduct experiments on three widely used benchmarks, CAMO, COD10K, and NC4K, following their official training and testing protocols. Performance is evaluated using three standard metrics \cite{11169412}: $S_{\alpha}$, $F_{\beta}$, and $E_{\phi}$.
The results of competing methods are adopted from their original publications. As shown in Tab.~\ref{CODRGB_SOTA}, LRNet achieves the best performance across all three metrics on COD10K, with an $S_{\alpha}$ of 0.903, an $F_{\beta}$ of 0.845, and an $E_{\phi}$ of 0.948.On NC4K, LRNet achieves the best performance across all three metrics, while on CAMO, it ranks first in two out of three metrics, demonstrating consistently competitive performance across different COD benchmarks. Notably, LRNet achieves these results without modifying its original architecture, despite being initially developed for underwater thermal wake segmentation. This cross-domain performance provides further evidence of the transferability of its low-to-high-level semantic interaction mechanism.
\subsection{Transfer to Infrared Small Target Detection}
Infrared small target detection (IRSTD) requires both fine-grained local target perception \cite{LCRNet} and non-local background modeling to exploit the self-similarity of background patches \cite{6595533,liu2023infrared}. This complementary modeling principle has also been exploited in model-driven methods \cite{9217948}, reflecting the intrinsic characteristics of infrared small target imagery. These properties make IRSTD a suitable testbed for evaluating whether LRNet's local-to-global feature interaction mechanism generalizes beyond thermal wake segmentation. We conduct experiments on three widely used benchmarks, IRSTD-1K, NUDT-SIRST, and NUAA-SIRST, following their official data splits. Performance is evaluated using three standard metrics: intersection over union (\(\mathrm{IoU}\)), probability of detection (\(P_d\)), and false alarm rate (\(F_a\)). To address the severe foreground-background imbalance, we adopt SoftIoU loss, as commonly used in IRSTD methods \cite{11537388}.
\begin{table}[t]
	\centering
	\caption{Quantitative comparison of our LRNet with SOTA IRSTD methods on three benchmark datasets. The metrics considered include $\mathrm{IoU}$ ($10^{-2}$), $P_d$ ($10^{-2}$), $F_a$ ($10^{-5}$). The best and second results are in \first{red} and \textcolor{blue}{\textbf{blue}}, respectively.}
	\footnotesize
	\renewcommand{\arraystretch}{1.0}
	\renewcommand{\tabcolsep}{0.7mm}
	\resizebox{\linewidth}{!}{
		\begin{tabular}{l|c|ccc|ccc|ccc}
			\noalign{\hrule height 1pt}
			\multicolumn{1}{c|}{\multirow{2}{*}{Methods}} & \multicolumn{1}{c|}{\multirow{2}*{Venue}} &  \multicolumn{3}{c|}{IRSTD-1K} & \multicolumn{3}{c|}{NUDT-SIRST} & \multicolumn{3}{c}{NUAA-SIRST}\\ \cline{3-11}
			{} & {}
			& $\mathrm{IoU}$ & $P_d$ & $F_a$ & $\mathrm{IoU}$ & $P_d$ & $F_a$ & $\mathrm{IoU}$ & $P_d$ & $F_a$\\\noalign{\hrule height 1pt}
			MSHNet \cite{MSHNet}& CVPR'24 & 64.83 & 92.78 & 7.14  & 75.96 & 95.23 & 8.28 &64.64 &98.16 &15.6 \\
			PConv \cite{yang2025pinwheel}& AAAI'25 &64.25 & 93.81 & 6.10 & 81.68 & 98.62 & 6.60 & 58.90 & 94.50 & 9.60\\
			MCFNet \cite{11568953} & TIP'26 & 68.37 & \second{95.24} & 2.81  & 87.13 & 99.26 & 1.47 &75.49 &\second{98.48} &4.11 \\
			RPCANet$^{++}$ \cite{11537388}& TPAMI'26 &64.94 & 89.70 &4.35 & 94.39 &98.41 & 1.34 &74.76 &\first{100.0} & 10.7\\
			DMCT \cite{11803110} & TPAMI'26 &66.40 & 92.26 &\second{2.01} & \first{95.26} &\first{99.26} & \first{0.06} &- &- &-\\
			NS-FPN  \cite{yuan2026seeing} & CVPR'26 & \second{69.29} & \second{95.24} &8.58 & 80.65 & 96.93 & 3.64 &\second{78.75} & \first{100.0} & \second{1.60}\\
			\hline
			LRNet & Ours'26 & \first{72.76} & \first{96.03} & \first{1.13} & \second{95.25} & \second{99.24} & \second{1.07} & \first{78.79} & \first{100.0} & \first{0.99}\\
			\noalign{\hrule height 1pt}
	\end{tabular}}
	\label{IRSTD_SOTA}
\end{table}
As shown in Tab.~\ref{IRSTD_SOTA}, LRNet achieves consistently strong performance across all three benchmarks, obtaining the best IoU on IRSTD-1K and NUAA-SIRST and the second-best on NUDT-SIRST, with only a marginal gap of 0.01 percentage points from the top-performing method. It achieves the highest $P_d$ on IRSTD-1K, tied-highest on NUAA-SIRST, and a near-best result on NUDT-SIRST, while attaining the lowest $F_a$ on IRSTD-1K and NUAA-SIRST. These results indicate that LRNet maintains a favorable balance between target detection and false alarm suppression, suggesting the applicability of its local-to-global feature interaction mechanism to infrared small target detection, where fine-grained target perception must be coupled with non-local background discrimination.
\subsection{Limitations}
\begin{figure}
	\centering
	\includegraphics[width=\linewidth]{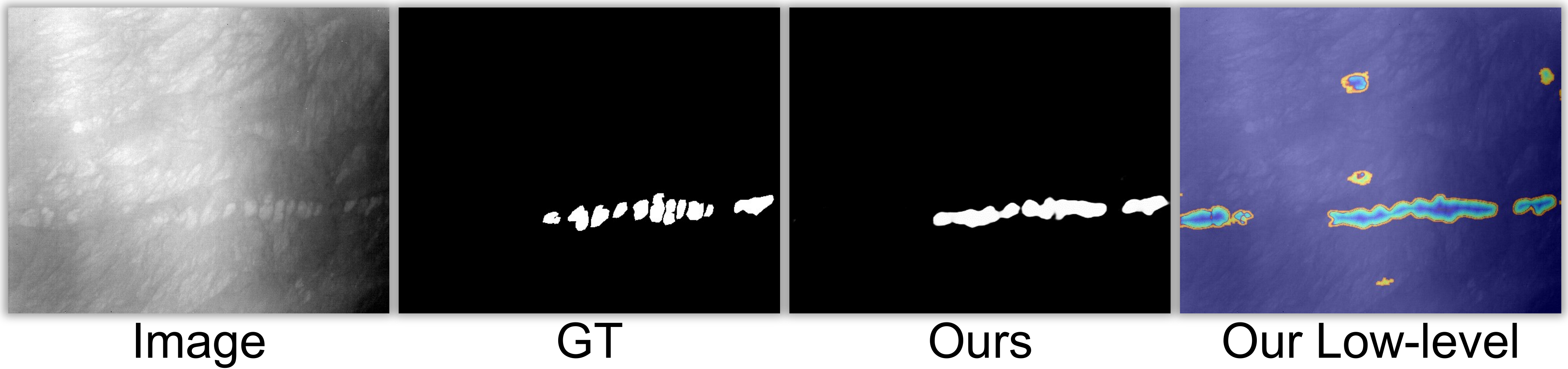}
	\caption{Visualization of the failure cases of our LRNet. When the vortices constituting the wake exhibit very large spatial scales, our LRNet can still effectively localize the vortices and the overall wake. However, it struggles to perform accurate pixel-wise segmentation of individual vortices, resulting in over-segmentation. This limitation arises because we employ a shallow CNN encoder in the vortex localization stage to capture low-level semantic information, which inherently results in a limited effective receptive field. [For better visual presentation, please zoom in the images.]}
	\label{fig:Failed}   
\end{figure}
A typical failure case is shown in Fig. \ref{fig:Failed}. For large-scale vortices, LRNet can accurately localize the wake and individual vortices but tends to over-segment their regions. Despite this limitation, it still outperforms the competing methods, as shown in Fig. \ref{fig:Visual}. This over-segmentation is primarily attributed to the limited effective receptive field of the shallow CNN used for low-level vortex localization. Although increasing network depth may expand the receptive field, it can also lead to the loss or corruption of low-level features \cite{11559117}, hindering the representation of faint, small vortices. Alternatively, large-kernel convolutions in shallow layers can expand the receptive field but may introduce overfitting and substantial computational costs on high-resolution feature maps \cite{11130640}. Therefore, achieving fine-grained segmentation of vortices across a wide range of scales remains an open challenge.

\section{Conclusion}\label{Section:Conclusion}
In response to the pressing demand for infrared anti-submarine detection, we present AVP-IR-Wake-Seg, a large-scale benchmark for underwater thermal wake segmentation, and propose LRNet, which integrates local vortex perception with global semantic reasoning. By coupling fine-grained vortex representations with high-level semantics, LRNet outperforms 31 competing methods across all 11 metrics. Experiments on camouflaged object detection and infrared small target detection further demonstrate its effectiveness.
\section*{Acknowledgment}
\noindent We thank the Institute of Vibration and Noise, Naval University of Engineering, and the National Key Laboratory on Ship Vibration and Noise for their help with data annotation.
\bibliographystyle{IEEEtran}

\newpage

\vfill

\end{document}